\pdfoutput=1
\documentclass{article}

\usepackage{arxiv}

\usepackage[utf8]{inputenc}
\usepackage[T1]{fontenc}
\usepackage{url}
\usepackage{booktabs}
\usepackage{array}
\usepackage{amsmath}
\usepackage{amssymb}
\usepackage{amsfonts}
\usepackage{mathtools}
\usepackage{amsthm}
\usepackage{nicefrac}
\usepackage{microtype}
\usepackage{graphicx}
\usepackage{xcolor}
\usepackage[square]{natbib}
\usepackage{algorithm}
\usepackage{algpseudocode}
\usepackage{hyperref}

\newcommand{\wtO}{\widetilde {O}}
\newcommand{\E}{\mathbb{E}}
\newcommand{\R}{\mathbb{R}}
\newcommand{\1}{\mathbf{1}}
\newcommand{\cA}{\mathcal{A}}
\newcommand{\cB}{\mathcal{B}}
\newcommand{\cC}{\mathcal{C}}
\newcommand{\cE}{\mathcal{E}}
\newcommand{\cF}{\mathcal{F}}
\newcommand{\cH}{\mathcal{H}}
\newcommand{\cT}{\mathcal{T}}
\newcommand{\Reg}{\mathrm{Reg}}
\newcommand{\gap}{\delta}
\newcommand{\nphases}{\widetilde L}
\newcommand{\Ber}{\operatorname{Ber}}
\newcommand{\Unif}{\operatorname{Unif}}
\newcommand{\Children}{\operatorname{Children}}
\newcommand{\KL}{\operatorname{KL}}
\newcommand{\TV}{\operatorname{TV}}
\newcommand{\MASTER}{\mathrm{MASTER}}
\DeclareMathOperator*{\argmax}{arg\,max}

\newtheorem{theorem}{Theorem}[section]
\newtheorem{proposition}[theorem]{Proposition}
\newtheorem{lemma}[theorem]{Lemma}
\newtheorem{corollary}[theorem]{Corollary}
\newtheorem{definition}[theorem]{Definition}
\newtheorem{assumption}[theorem]{Assumption}
\newtheorem{remark}[theorem]{Remark}

\title{Adaptive Continuum-Armed Bandits under H\"older Gap Drift}

\author{
  Faiz Akhtar\\
  Machine Learning Lab\\
  IIIT Hyderabad\\
  Hyderabad, India\\
  \texttt{faiz.akhtar@research.iiit.ac.in}
  \And
  Monosij Roy\\
  Machine Learning Lab\\
  IIIT Hyderabad\\
  Hyderabad, India\\
  \texttt{monosij.roy@research.iiit.ac.in}
  \And
  Sujit Gujar\\
  Machine Learning Lab\\
  IIIT Hyderabad\\
  Hyderabad, India\\
  \texttt{sujit.gujar@iiit.ac.in}
}

\begin{document}

\maketitle

\begin{abstract}
Non-stationary bandit algorithms often assume arbitrary distributional
changes, which can yield overly conservative regret bounds that scale with
the number of environmental shifts. We study a structured continuum-armed
bandit setting that combines Lipschitz spatial smoothness with a
H\"older gap environment, in which the
suboptimality gap of every fixed arm is a H\"older function of normalized
time with exponent $\beta$ and coefficient $\lambda$.
For every $0<\beta\le2$, we show that the existing Multi-Depth Bin
Elimination (MDBE) algorithm, without knowing
$\beta$ or $\lambda$, achieves
$\widetilde O_\beta\!\left(
T^{2/3}
+
T^{\frac{2\beta+1}{3\beta+1}}
\lambda^{\frac{1}{3\beta+1}}
\right)$
dynamic regret over $T$ rounds. A matching lower bound establishes minimax optimality in
this regime up to logarithmic factors. For every fixed $\beta>2$, we
further prove the higher-order guarantee
$\widetilde O_\beta\!\left(
T^{2/3}
+
T^{5/7}(1+\lambda)^{1/7}
\right)$.
For $\beta>2$, this MDBE guarantee saturates at quadratic temporal
regularity; whether the minimax rate itself exhibits such saturation remains
open.
\end{abstract}

\section{Introduction}
\label{sec:intro}

\emph{Multi-armed bandit} (MAB) problems model sequential decision-making under uncertainty, where a learner repeatedly selects actions, called \emph{arms}, and observes stochastic rewards with unknown means~\citep{lattimore2020bandit}. Bandit formulations underpin a wide range of applications, including truthful mechanisms for sponsored search auctions~\citep{dassarma2012truthful}, expertsourcing~\citep{jain2018quality}, and reverse auctions~\citep{patra2026truthful}, as well as demand response in smart grids~\citep{chandlekar2023novel}, federated learning with fairness and privacy guarantees~\citep{solanki2024fairness}, and combinatorial selection under a budget~\citep{das2022budgeted}. Classical bandit models assume that these reward distributions remain fixed over time, resulting in a \emph{stationary} environment~\citep{auer2002finite}. In many applications, however, the environment evolves. Consumer demand changes with seasons and market trends, treatment effectiveness may vary as patient populations or diseases evolve, and communication quality fluctuates with network conditions. In such \emph{non-stationary} settings, earlier observations become progressively less informative, fundamentally changing the exploration--exploitation trade-off. A central objective is therefore to exploit regularity in the environmental evolution without knowing its rate of change in advance.

Existing approaches characterize non-stationarity through quantities such as the \emph{number of abrupt changes}~\citep{auer2002nonstochastic,garivier2011upper}, the \emph{total variation budget}~\citep{besbes2014stochastic}, or the number of \emph{significant shifts} that produce statistically detectable regret~\citep{suk2022tracking}. A complementary line of work imposes temporal smoothness. In finite-armed bandits, \citet{jia2023smooth} study a two-arm setting in
which the arm-mean trajectories are H\"older-smooth over normalized time
for $\beta\in\{1,2\}$, while \citet{suk2025adaptive} imposes
H\"older regularity with exponent $\beta$ and coefficient $\lambda$ directly on
each arm's \emph{gap} to the instantaneous optimum.
In continuum-armed bandits, spatial regularity is instead essential: classical Lipschitz-bandit results exploit similarity between nearby arms, and \citet{Nguyen2025} extend this framework to arbitrary non-stationary reward sequences through the \emph{Multi-Depth Bin Elimination} (MDBE) algorithm. Over $T$ rounds, their guarantee scales as
$\widetilde O(\nphases^{1/3}T^{2/3})$, where $\nphases$ is the number of significant phases. This bound is minimax optimal for arbitrary spatially Lipschitz reward sequences, but it does not reflect whether the gaps evolve gradually over time.

\paragraph{This work.}
We study non-stationary continuum-armed bandits under \emph{gradual gap drift}. Our model combines two complementary forms of structure:
\begin{itemize}
    \item \textbf{Spatial smoothness.}
    At every round, the mean reward is $1$-Lipschitz over the action space $[0,1]$, so nearby arms have similar expected rewards.

    \item \textbf{Temporal regularity.}
    For every fixed arm, its gap to the instantaneous optimum is the restriction of a $(\beta,\lambda)$-H\"older function of normalized time (Section~\ref{sec:setting}).
\end{itemize}
This setting extends H\"older gap regularity from finite action sets~\citep{suk2025adaptive} to a continuous action space. We ask:

\begin{quote}
\emph{Can temporal gap regularity be exploited to improve upon the generic shift-dependent regret guarantee of MDBE, without providing the learner with\/ $\beta$ or\/ $\lambda$?}
\end{quote}

We answer this question affirmatively, with two distinct regimes. (i) For
$0<\beta\le2$, the existing MDBE algorithm requires \emph{no modification}:
its phase-wise guarantee automatically converts temporal H\"older regularity
into a smoothness-dependent dynamic-regret bound, $\wtO_\beta\!\left(
T^{2/3}
+
T^{\frac{2\beta+1}{3\beta+1}}
\lambda^{\frac{1}{3\beta+1}}
\right)$ that is minimax-optimal up
to logarithmic factors. (ii) For every fixed $\beta>2$, the same algorithm
satisfies a quadratic-saturation bound of order
$\wtO_\beta\!\left(
T^{2/3}+T^{5/7}(1+\lambda)^{1/7}
\right)$. Whether this higher-order guarantee is minimax
optimal for $\beta>2$ remains unresolved.

\paragraph{A structural barrier and our resolution.}
Extending finite-arm arguments to a continuum is not immediate. In a finite action set, the collection of arms that can become optimal is finite. This permits zero-crossing and Rolle's theorem~\citep{rudin1976principles} arguments that control how frequently H\"older-smooth gaps can return to zero~\citep{suk2025adaptive}. In a continuum, however, the identity of the optimizer may vary through an uncountable collection of arms, so an argument based on enumerating optimal arms no longer applies.

Our analysis instead relies on an \emph{optimizer-contact growth principle}. Consider the gap of an arm that is optimal at round $t_0$ as a function of normalized time $u=t/T$. It vanishes at the sampled time $u_0=t_0/T$ and is nonnegative at the neighboring sampled times $u_0\pm1/T$. For $0<\beta\le2$, these conditions prevent the gap from growing faster than
$O_\beta\!\left(\lambda |u-u_0|^\beta\right)$
at subsequent sampled times $u$, even though the first derivative is not assumed to be uniformly bounded. Consequently, an arm that has just been optimal cannot accumulate statistically detectable regret over an arbitrarily short interval. Every completed significant phase must therefore have a minimum duration determined by $(T,\beta,\lambda)$.

Combining this minimum-duration property with MDBE's phase-wise continuum-bandit guarantee yields the desired regret rate. The two structural assumptions play distinct roles: \emph{spatial Lipschitzness} gives the stationary complexity $h^{2/3}$ of a phase of $h$ rounds and enables the MDBE guarantee, whereas \emph{temporal H\"older regularity} controls how short a completed significant phase can be.

For $\beta>2$, neighboring nonnegativity no longer controls the
unrestricted quadratic and higher-order Taylor coefficients directly.
Nevertheless, because the sampled gaps lie in $[0,1]$ and the H\"older
condition constrains the highest derivative, the smooth functions of time
that interpolate the gaps (\emph{gap witnesses}) have curvature uniformly
bounded by $O_\beta(1+\lambda)$. Optimizer contact
then gives quadratic growth of order
$O_\beta((1+\lambda)|u-u_0|^2)$, which yields a minimum phase duration of
order $\Omega_\beta\bigl((T^2\log T/(1+\lambda))^{3/7}\bigr)$. Combining this duration with the phase-wise MDBE guarantee produces the
$T^{5/7}$ higher-order bound. 

\begin{table}[t]
\centering
\small
\setlength{\tabcolsep}{4pt}
\begin{tabular}{@{}
    >{\raggedright\arraybackslash}p{0.155\textwidth}
    >{\raggedright\arraybackslash}p{0.405\textwidth}
    c
    p{0.30\textwidth}
    @{}}
\toprule
\multicolumn{1}{c}{\textbf{Work}}
&
\multicolumn{1}{c}{\textbf{Setting and temporal structure}}
&
\textbf{Adaptive?}
&
\multicolumn{1}{c}{\textbf{Dynamic-regret upper bound}}
\\
\midrule

\citet{manegueu2021generalized}
&
$K$ arms; piecewise $\beta$-H\"older arm-mean
trajectories, $0<\beta\le 1$
&
No
&
$\widetilde{O}\!\left(
\sqrt{KTM^\star}
+
K^{\frac{2\beta}{2\beta+1}}
T^{\frac{\beta+1}{2\beta+1}}
\right)$
\\

\citet{slivkins2014contextual}
&
$K$ arms; Lipschitz arm-mean trajectories with
per-round drift $\lambda/T$ $(\beta=1)$
&
No
&
$\widetilde{O}\!\left(
\sqrt{KT}
+
T^{2/3}\lambda^{1/3}K^{1/3}
\right)$
\\

\citet{jia2023smooth}
&
Two arms; $\beta$-H\"older arm-mean trajectories,
$\beta\in\{1,2\}$; rates optimal in $T$
&
No
&
$\widetilde{O}\!\left(
\sqrt{T}
+
T^{\frac{\beta+1}{2\beta+1}}
\lambda^{\frac{1}{2\beta+1}}
\right)$
\\

\citet{k2025slowly}
&
$K$ arms; per-round drift $\lambda/T$ $(\beta=1)$; matching
minimax lower bound and instance-dependent guarantee
&
No
&
$\widetilde{O}\!\left(
\sqrt{KT}+T^{2/3}\lambda^{1/3}K^{1/3}
\right)$
\\

\citet{suk2025adaptive}
&
$K$ arms; $\beta$-H\"older regularity imposed on the absolute
suboptimality gaps, for every $\beta>0$
&
Yes
&
$\displaystyle
\wtO_\beta\!\left(
\sqrt{KT}
+
T^{\frac{\beta+1}{2\beta+1}}
\lambda^{\frac{1}{2\beta+1}}
K^{\frac{\beta}{2\beta+1}}
\right)$
\\

\citet{Nguyen2025}
&
Continuum actions $[0,1]$; spatially Lipschitz rewards; arbitrary
temporal changes with $\nphases$ significant phases
&
Yes
&
$\displaystyle
\wtO\!\left(
\nphases^{1/3}T^{2/3}
\right)$
\\

\midrule

\textbf{This work}, $0<\beta\le2$
&
Continuum actions $[0,1]$; spatially Lipschitz rewards;
$\beta$-H\"older absolute gaps
&
\textbf{Yes}
&
$\displaystyle
\wtO_\beta\!\left(
T^{2/3}
+
T^{\frac{2\beta+1}{3\beta+1}}
\lambda^{\frac{1}{3\beta+1}}
\right)$
\\

\textbf{This work}, fixed $\beta>2$
&
Continuum actions $[0,1]$; spatially Lipschitz rewards;
$\beta$-H\"older absolute gaps
&
\textbf{Yes}
&
$\displaystyle
\wtO_\beta\!\left(
T^{2/3}
+
T^{5/7}(1+\lambda)^{1/7}
\right)$
\\

\bottomrule
\end{tabular}

\parbox{\textwidth}{\small
\emph{Notes.}
``Adaptive'' means that the learner need not know the relevant temporal
smoothness or non-stationarity parameters in advance. H\"older classes are
meant in the standard sense of \citet{Tsybakov2009}. \citeauthor{manegueu2021generalized} assume a unit H\"older
coefficient, so no $\lambda$ appears in their bound; $M^\star$ is their
number of smooth segments. For \citeauthor{jia2023smooth}, $\lambda$ is
their H\"older constant $L$. We write per-round drift bounds as
$\lambda/T$. The rates are not directly comparable across all rows
because the works differ in their action spaces and in whether temporal
regularity is imposed on arm means or on absolute gaps.}

\vspace{6pt}
\caption{Comparison with closely related smooth and non-stationary bandit
results. The displayed bounds suppress logarithmic factors, constants, and
the trivial cap at $T$.}
\label{tab:related-work-comparison}
\end{table}

\paragraph{Contributions.}
Our main contributions are as follows:

\begin{enumerate}
    \item \textbf{H\"older gap drift in continuum-armed bandits.}
    We study a non-stationary continuum-armed model combining spatially
    Lipschitz rewards with temporally H\"older-smooth absolute gaps. To our
    knowledge, this provides the first minimax characterization for
    one-dimensional Lipschitz continuum-armed bandits under H\"older gap
    regularity for every $0<\beta\le2$ (Theorem~\ref{thm:minimax-lower}, Theorem~\ref{thm:upper-below-two}).

    \item \textbf{Phase-duration analysis in two smoothness regimes.}
    
    For $0<\beta\le2$, we establish an optimizer-contact growth principle and
    prove that every completed significant phase has length at least
    $\Omega_\beta\bigl((T^\beta\log T/\lambda)^{3/(3\beta+1)}\bigr)$.
    
    For $\beta>2$, we show that bounded sampled gaps and H\"older
    regularity yield uniform curvature control, leading instead to the
    quadratic phase-duration bound
    $\Omega_\beta\bigl((T^2\log T/(1+\lambda))^{3/7}\bigr)$ (Lemma~\ref{lem:phase-length-below-two}, Theorem~\ref{thm:upper-higher-order}).

    \item \textbf{Automatic adaptation of MDBE.}
    For every $0<\beta\le2$, the MDBE algorithm~\citep{Nguyen2025} achieves
    $\wtO_\beta\bigl(T^{2/3}+T^{\frac{2\beta+1}{3\beta+1}}
    \lambda^{\frac{1}{3\beta+1}}\bigr)$,
    as stated in Theorem~\ref{thm:upper-below-two}. For every fixed
    $\beta>2$, it additionally satisfies
    $\wtO_\beta\bigl(T^{2/3}+T^{5/7}(1+\lambda)^{1/7}\bigr)$, as stated in
    Theorem~\ref{thm:upper-higher-order}.

\end{enumerate}

Thus, we obtain a matching minimax characterization for $0<\beta\le2$ and a
general quadratic-saturation upper bound for every fixed $\beta>2$.

Table~\ref{tab:related-work-comparison} summarizes the closest
smooth non-stationary bandit guarantees and highlights the distinction
between finite-action reward-smooth models, significant-shift models, and
our continuum-action H\"older gap setting.

\section{Related Work}

Stationary continuum-armed bandits with Lipschitz rewards exploit metric
structure through uniform discretization, adaptive zooming, and hierarchical
optimistic optimization. For arbitrary Lipschitz mean rewards on action space
$\mathcal A=[0,1]$, the worst-case minimax regret is of order $T^{2/3}$,
up to logarithmic factors
\citep{kleinberg2004nearly,kleinberg2008multi,bubeck2011xarmed,
magureanu2014lipschitz}.
Non-stationary bandits are commonly parameterized by the number of abrupt
switches or a total-variation budget
\citep{auer2002nonstochastic,garivier2011upper,
besbes2014stochastic}.
Suk and Kpotufe introduced significant arm switches, which disregard changes
that do not generate statistically detectable cumulative regret
\citep{suk2022tracking}. Nguyen et al.\ extended this notion to Lipschitz
action spaces and proposed Multi-Depth Bin Elimination (MDBE), obtaining a
parameter-free dynamic-regret guarantee in terms of the number of significant
shifts \citep{Nguyen2025}. Significant shifts have also been tracked in
nonparametric contextual bandits with finitely many arms
\citep{SukKpotufe2023} and in infinite-armed bandits with a reservoir of
arms but no spatial structure \citep{suk2025infinite}. Non-stationarity can also
affect the action set itself, for example when new arms keep arriving over
time~\citep{ghalme2021ballooning} or when an arbitrary subset of arms is
unavailable in each round~\citep{kumar2025volatile}; in our setting, the
action set is fixed and only the gaps drift.

Slivkins'
contextual-metric framework includes constrained temporal change as an
application \citep{slivkins2014contextual}, while Krishnamurthy and Gopalan
bound the one-step drift of each arm's mean reward
\citep{k2025slowly}. Manegueu et al.\ study locally polynomial
and locally H\"older-smooth arm-mean trajectories
\citep{manegueu2021generalized}. \citet{jia2023smooth} study the two-arm setting with arm means that are
$\beta$-H\"older functions of normalized time for
$\beta\in\{1,2\}$ and obtain the dynamic-regret rate
$\wtO\!\left(
\sqrt{T}
+
T^{\frac{\beta+1}{2\beta+1}}
\lambda^{\frac{1}{2\beta+1}}
\right)$, which is minimax optimal in $T$ for a fixed H\"older
coefficient. In contrast, Suk imposes H\"older regularity on the
absolute suboptimality gaps and obtains adaptive minimax rates for finitely
many arms \citep{suk2025adaptive}. These reward-smooth and finite-arm models
do not directly cover a continuous action space with temporal regularity
imposed only on the gaps.

\paragraph{Reduction to finitely many arms.}
\citet{suk2025adaptive} analyzes META (Meta-Elimination while Tracking
Arms;~\citealp{suk2022tracking}) for $K$ arms. Running it on a $K$-point grid
recovers our rate for $\beta\le1$, where the grid gaps stay
$(\beta,2\lambda)$-H\"older, but only if $\beta$ and $\lambda$ are known,
since they determine $K$. For $\beta>1$, the best grid point switches as
the optimizer moves, so the grid gaps have kinks and the reduction gives
only $\wtO(T^{3/4})$. There, \citet{suk2025adaptive} applies Rolle's theorem
to an arm that is optimal at $\lceil\beta\rceil$ rounds of a long phase,
whereas in a continuum each action may be optimal only once. Our
optimizer-contact argument (Lemma~\ref{lem:contact-below-two}) replaces
Rolle's theorem, and MDBE selects the discretization itself.

\section{Model and Preliminaries}
\label{sec:setting}

We write $[T]:=\{1,\ldots,T\}$ for a time horizon of length
$T$ and let $\cA$ denote the action space. An oblivious environment
fixes a sequence of mean reward functions
$\{\mu_t:\cA\to[0,1]\}_{t=1}^T$ before the interaction begins.
Table~\ref{tab:supp-notation} in the appendix summarizes the notation.

\paragraph{Problem Setup and Dynamic Regret.}
At each round $t\in[T]$, the learner selects an action
$X_t\in\cA$ based on the history $\cF_{t-1}$ and observes a reward
$Y_t\in[0,1]$. Conditional on the selected action, $Y_t$ is independent
of $\cF_{t-1}$ and satisfies $\E[Y_t\mid\cF_{t-1},X_t]=\mu_t(X_t)$.

At round $t$, define the instantaneous optimal
mean and the \emph{absolute gap} of an action $x\in\cA$ by
\begin{equation}
    \mu_t^\star
    :=
    \sup_{x\in\cA}\mu_t(x),
    \qquad
    \gap_t(x)
    :=
    \mu_t^\star-\mu_t(x).
    \label{eq:gap}
\end{equation}
Performance is measured by the \emph{dynamic pseudo-regret}, hereafter
called dynamic regret,
\[
    \Reg_T
    :=
    \sum_{t=1}^T \gap_t(X_t).
\]
Our objective is to minimize $\E[\Reg_T]$, where the expectation is over
the learner's internal randomization and the stochastic feedback. We
write $\Reg_T(\pi)$ and $\E_\nu$ to specify the policy $\pi$ (the
learner's rule for choosing $X_t$) or the environment $\nu$ (the reward
distributions, with means $\mu_t$). A subscript $\beta$ on
$O,\Omega,\Theta,\wtO$ or on constants $c_\beta,C_\beta$ marks dependence
on $\beta$ alone; such constants may differ between statements, and
$\wtO$ also hides logarithmic factors.

The interaction above encompasses several standard bandit models.
In \emph{stationary stochastic bandits}, the mean rewards are fixed,
so that $\mu_t(\cdot)=\mu(\cdot)$ for every $t\in[T]$
\citep{auer2002finite}. Piecewise-stationary or switching models instead
allow abrupt changes but bound the number of breakpoints in the reward
sequence \citep{auer2002nonstochastic,garivier2011upper}, whereas
variation-budget models bound the cumulative magnitude of the changes
\citep{besbes2014stochastic}. At a comparator level, non-stationarity
may also be summarized by the number of times the identity of an
instantaneous optimal arm changes.

Our setting combines the continuum-action and significant-shift
framework of \citet{Nguyen2025} with the H\"older gap model of \citet{suk2025adaptive}. In
particular, we take $\cA=[0,1]$, impose spatial Lipschitz continuity on
each mean reward function, and require the absolute gap of every fixed
action to admit a temporally H\"older-smooth witness over normalized
time. Neither the H\"older exponent $\beta$ nor the coefficient $\lambda$ is
known to the learner.

\paragraph{Spatial Lipschitz Structure.}
For a continuous action space, some relation between nearby actions is
necessary: without spatial regularity, observations at one action need
not provide any information about the uncountably many other actions.
We therefore assume that each mean reward function is 1-Lipschitz:
\begin{equation}
    |\mu_t(x)-\mu_t(y)|
    \le
    |x-y|,
    \qquad
    \forall x,y\in\cA,\quad \forall t\in[T]
    \label{eq:spatial}
\end{equation}
Under this assumption, classical stationary continuum-armed bandit
algorithms attain the minimax regret scale
$\widetilde{\Theta}(T^{2/3})$ on $\cA=[0,1]$
\citep{kleinberg2004nearly,bubeck2011xarmed}.

Because $\cA=[0,1]$ is compact and $\mu_t$ is continuous under
condition~\eqref{eq:spatial}, the supremum in~\eqref{eq:gap} is
attained. Hence, for every $t\in[T]$, there exists an optimal action
$x_t^\star\in\arg\max_{x\in\cA}\mu_t(x)$, so that
$\mu_t^\star=\mu_t(x_t^\star)$.

\paragraph{Significant Shifts and Phases.}
We use the notion of significant shifts underlying the
Multi-Depth Bin Elimination (MDBE) analysis of
\citet{Nguyen2025}. It counts only changes that cause every fixed
action to accumulate statistically detectable regret.

\begin{definition}[Unsafe action {\citep{Nguyen2025}}]
\label{def:unsafe}
For integers $1\le s_1<s_2\le T$, an action $x\in\cA$ is
\emph{unsafe} on $[s_1,s_2]$ if
\begin{equation}
    \sum_{t=s_1}^{s_2}\gap_t(x)
    \ge
    (\log T)(s_2-s_1)^{2/3}.
    \label{eq:unsafe}
\end{equation}
Otherwise, $x$ is \emph{safe} on that interval.
\end{definition}

The threshold in~\eqref{eq:unsafe} is calibrated to the
one-dimensional stationary Lipschitz-bandit regret scale
\citep{kleinberg2004nearly,bubeck2011xarmed}. Thus, a change is
regarded as significant only after it creates cumulative regret beyond
the stationary statistical scale.

\begin{definition}[Significant shifts and phases {\citep{Nguyen2025}}]
\label{def:phases}
Set $\tau_0=1$. For $i\ge1$, suppose that $\tau_{i-1}$ has been
defined. If there exists a round
$\tau\in(\tau_{i-1},T]$ such that, for every action $x\in\cA$, there
exist integers $s_1<s_2$ satisfying $[s_1,s_2]\subseteq[\tau_{i-1},\tau]$
on which $x$ is unsafe according to Definition~\ref{def:unsafe}, then
let $\tau_i$ be the smallest such round. If no such round exists, set
$\tau_i:=T+1$ and $\nphases:=i$, and terminate the construction.

The resulting endpoints
$1=\tau_0<\tau_1<\cdots<\tau_{\nphases}=T+1$
define the $\nphases$ \emph{significant phases}
\[
    I_i
    :=
    [\tau_{i-1},\tau_i),
    \qquad
    h_i
    :=
    \tau_i-\tau_{i-1},
    \qquad
    i\in[\nphases].
\]
Thus, $\tau_1,\ldots,\tau_{\nphases-1}$ are the completed
significant shifts, whereas $I_{\nphases}$ is the terminal,
possibly incomplete phase.
\end{definition}

The phase-wise MDBE analysis yields expected dynamic regret of order
$\wtO(\nphases^{1/3}T^{2/3})$.
The central structural question is therefore how temporal regularity
restricts the number and lengths of significant phases.

\paragraph{Temporal H\"older Gap Regularity.}
We impose temporal regularity on the \emph{absolute gaps}, rather than
directly on the mean reward functions. The model is therefore
insensitive to common time-dependent shifts applied to all actions,
provided that the resulting rewards remain in the admissible range
(see Section~\ref{sec:mdbe-reduction}).

\begin{definition}[Spatially Lipschitz H\"older gap environment: $\cH_T(\beta,\lambda)$]
\label{def:holder}
Fix a H\"older exponent (or order) $\beta>0$ and coefficient
$\lambda\ge0$, and let
$m:=\lceil\beta\rceil-1$ be the largest integer strictly smaller than
$\beta$, so that $\beta-m\in(0,1]$. An environment belongs to
$\cH_T(\beta,\lambda)$ if it satisfies the spatial Lipschitz
condition~\eqref{eq:spatial} and, for every fixed action $x\in\cA$,
there exists an $m$-times differentiable witness function
$f_x:[0,1]\to\R$ such that
\begin{equation}
    f_x(t/T)
    =
    \gap_t(x),
    \qquad
    t\in[T],
    \label{eq:witness-grid}
\end{equation}
and
\begin{equation}
    \left|
        f_x^{(m)}(u)-f_x^{(m)}(v)
    \right|
    \le
    \lambda |u-v|^{\beta-m},
    \quad
    \forall u,v\in[0,1].
    \label{eq:holder}
\end{equation}
Here, $f_x^{(0)}:=f_x$.
\end{definition}

As in \citet{suk2025adaptive}, an $m$-times differentiable
$f:[0,1]\to\R$ is \emph{$(\beta,\lambda)$-H\"older} if $f^{(m)}$
satisfies~\eqref{eq:holder}, and the smallest such $\lambda$ is its
\emph{H\"older coefficient}. This is the standard H\"older class
\citep[Definition~1.2]{Tsybakov2009}: for integer $\beta$, $f_x^{(\beta-1)}$ must be
$\lambda$-Lipschitz, so for $\beta=1$ every gap changes by at most
$\lambda/T$ per round. Definition~\ref{def:holder} is thus the H\"older
gap condition of \citet{suk2025adaptive}, imposed on every action of
$[0,1]$, combined with spatial Lipschitzness.
We call $(f_x)_{x\in\cA}$ a \emph{witness family} and each $u=t/T$,
$t\in[T]$, a \emph{sampled time}, \emph{interior} if $1<t<T$. Only the
values of $f_x$ at sampled times must equal gaps, so $f_x$ need not be
nonnegative between them.

\paragraph{Example (moving peak).}
For an infinitely differentiable $x^\star:[0,1]\to[0,1]$ and $0<A\le1/2$,
let $\mu_t(x)=1-A\bigl(x-x^\star(t/T)\bigr)^2$, so $x_t^\star=x^\star(t/T)$. Each $\mu_t$ is
$1$-Lipschitz with values in $[1/2,1]$, and each gap
$f_x(u)=A\bigl(x-x^\star(u)\bigr)^2$ is infinitely differentiable with
derivatives bounded uniformly in $x$. So this environment lies in
$\cH_T(\beta,\lambda)$ for every $\beta>0$, with $\lambda$ depending only
on $\beta$, $A$, and $x^\star$.

\section{Minimax Lower Bound and Optimality up to Order Two}
\label{sec:lower-bound}

We first establish a minimax lower bound for the environment class
$\cH_T(\beta,\lambda)$. For $0<\beta\le2$, this lower bound will match
the upper bound proved later in Theorem~\ref{thm:upper-below-two}, up to
logarithmic factors. The construction applies to every $\beta>0$, although
it does not generally match the quadratic-saturation upper bound when
$\beta>2$.

Fix $\varepsilon\in(0,1/16]$.  Place
$N=\Theta(1/\varepsilon)$ centers $x_1,\ldots,x_N$ in $[0,1]$ so that the
supports of the functions $g_j$ below are disjoint. For an envelope
$q_t\in[0,2\varepsilon]$, define the Bernoulli mean rewards
\[
    g_j(x):=\left(1-\frac{|x-x_j|}{2\varepsilon}\right)_+,
    \qquad
    \mu_t^{(j)}(x):=\frac12+q_tg_j(x).
\]
Every such reward function is $1$-Lipschitz in $x$.
We call $g_j$ the \emph{tent} at $x_j$ and $q_t$ its \emph{height} at
round $t$. The
\emph{hidden index} $J$, drawn uniformly from $[N]$ and unknown to the
learner, specifies which tent is present; $\nu_j$ denotes the environment
with $J=j$. The \emph{Bayes regret}
$N^{-1}\sum_j\E_{\nu_j}[\Reg_T]$ of a policy is an average over $j$, so
it never exceeds $\sup_\nu\E_\nu[\Reg_T]$.

\begin{lemma}[A hidden tent over one block]
\label{lem:hidden-tent-block}
Consider a block of $h$ rounds. Suppose that
$0\le q_t\le c_1\varepsilon$ throughout the block and
$q_t\ge c_2\varepsilon$ on at least $c_3h$ rounds, where
$c_1,c_2,c_3>0$ are fixed numerical constants and
$c_1\varepsilon\le 1/4$.
There exist constants $c_4,c_5>0$, depending only on
$c_1,c_2,c_3$, such that, whenever
$h\varepsilon^3\le c_4$, every policy has Bayes regret over the block at
least $c_5h\varepsilon$ when $J$ is uniform on $[N]$.
The same statement holds conditionally on any history
when a fresh hidden index is drawn at the beginning of the
block.
\end{lemma}
\paragraph{Proof sketch.}
If $J=j$, action $x$ has gap $q_t(1-g_j(x))$, so the regret
over the block is $\sum_tq_t$ minus the tent mass $\sum_tq_tg_j(X_t)$ that
the learner collects. Averaged over the hidden index, a round hits the
tent with probability $O(\varepsilon)$ and then reveals only $O(\varepsilon^2)$
information. Hence, compared with the null environment of constant mean
$1/2$, the average Kullback--Leibler divergence over the block is
$O(h\varepsilon^3)$. A change-of-measure argument then shows that, below a
sufficiently small information budget, the learner cannot locate the tent
and collects at most half of $\sum_tq_t\ge c_2c_3h\varepsilon$, which gives the
stated regret. Lemma~\ref{lem:supp-hidden-tent} in
Appendix~\ref{app:lower-proof} gives the full proof.

\begin{theorem}[Minimax dynamic-regret lower bound]
\label{thm:minimax-lower}
For every fixed $\beta>0$, there are constants $c_\beta,T_\beta>0$ such that,
for every $T\ge T_\beta$ and $\lambda\ge0$,
\begin{equation}
\inf_\pi\sup_{\nu\in\cH_T(\beta,\lambda)}
\E_\nu[\Reg_T(\pi)]
\ge c_\beta\min\Bigl\{T,\;T^{2/3}
+T^{\frac{2\beta+1}{3\beta+1}}
\lambda^{\frac{1}{3\beta+1}}
\Bigr\}.
\label{eq:minimax-lower}
\end{equation}
Combined with Theorem~\ref{thm:upper-below-two}, this establishes, for
$0<\beta\le2$, matching polynomial dependence on $T$ and $\lambda$, up to
logarithmic factors and constants depending on $\beta$.
\end{theorem}

\paragraph{Proof sketch.}
For the time-varying component, partition the horizon into blocks of length
$h$, draw a fresh hidden tent in each block, and multiply its height by a
polynomial temporal bump whose derivatives of order below $\lceil\beta\rceil$
vanish at the block boundaries, so that the tent can be redrawn without
leaving the H\"older class.  For every
fixed action, the resulting gap witness has H\"older coefficient
$O_\beta(\varepsilon(T/h)^\beta)$; smoother drift or a smaller $\lambda$
therefore forces longer blocks.  Choose
$\varepsilon=\Theta(h^{-1/3})$ so that
Lemma~\ref{lem:hidden-tent-block} applies, and then take the shortest
admissible block length
$h=\Theta_\beta\bigl((T^\beta/\lambda)^{3/(3\beta+1)}\bigr)$
for intermediate $\lambda$.  Each block contributes
$\Omega(h^{2/3})$ regret, so summing over $T/h$ blocks gives the temporal term
in \eqref{eq:minimax-lower}.  A stationary hidden tent gives the
$T^{2/3}$ term.  The small-$\lambda$ and large-$\lambda$ boundary regimes are
handled, respectively, by the stationary construction and by constant-size
blocks, yielding the linear cap.  Complete calibration and change-of-measure
details are in Appendix~\ref{app:lower-proof}.

\section{MDBE}
\label{sec:upper-bounds}

We use MDBE as introduced by \citet{Nguyen2025}. Its fixed-horizon form
takes $T$ as input. If $T$ is
unknown, restart MDBE over geometrically doubling epochs; the standard
doubling trick preserves all displayed regret orders
\citep{besson2018doubling}. Since MDBE is not an algorithmic contribution,
we defer its pseudocode and eviction rule to Appendix~\ref{app:mdbe} and
use Theorem~2 of \citet{Nguyen2025}, rewritten below in our notation.

\subsection{MDBE and the Phase-Wise Reduction}
\label{sec:mdbe-reduction}

\paragraph{How MDBE works.}
MDBE runs in blocks $\bar d=1,2,\ldots$ of $8^{\bar d}$ rounds; block
$\bar d$ uses the depth-$\bar d$ dyadic partition of $[0,1]$ into
$2^{\bar d}=(8^{\bar d})^{1/3}$ bins, the stationary discretization. It samples hierarchically among surviving bins and evicts
a bin once its importance-weighted estimated cumulative gap to another bin
exceeds a confidence-plus-discretization threshold. Random replays at
coarser depths $d<\bar d$ re-test evicted bins, and MDBE restarts once every bin of
the current block has been evicted.

\begin{theorem}[Phase-wise MDBE guarantee {\citep{Nguyen2025}}]
\label{thm:nguyen-phase}
Let $I_1,\ldots,I_{\widetilde L}$ be the significant phases from
Definition~\ref{def:phases}, with lengths
$h_1,\ldots,h_{\widetilde L}$.  There is a universal constant $C>0$ such
that
\[
    \E\!\left[\Reg_T(\mathrm{MDBE})\right]
    \le
    C(\log T)^2
    \sum_{i=1}^{\widetilde L} h_i^{2/3}.
\]
\end{theorem}

We use Theorem~\ref{thm:nguyen-phase} as a black box.  Since
$z\mapsto z^{2/3}$ is concave and
$\sum_{i=1}^{\widetilde L}h_i=T$,
\begin{equation}
    \sum_{i=1}^{\widetilde L}h_i^{2/3}
    \le
    \widetilde L^{1/3}T^{2/3}.
    \label{eq:phase-concavity}
\end{equation}
The remaining task is therefore structural: we must determine how temporal
H\"older regularity constrains the lengths of completed significant phases.

\paragraph{Common time-varying shifts.}
Adding the same $b_t$ to every $\mu_t(x)$, with rewards kept in $[0,1]$,
changes neither the gaps, the regret, nor the phases. MDBE's eviction test uses only estimated relative bin gaps, whose
means are invariant, and its concentration bounds need only
$Y_t\in[0,1]$; hence all our bounds hold unchanged.

\subsection{Smoothness-Adaptive Upper Bounds}
\label{sec:smoothness-adaptive-bounds}

We now translate temporal H\"older regularity into lower bounds on the
duration of completed significant phases.  For $0<\beta\le2$, this yields the
full smoothness-dependent rate.  For every $\beta>2$, since
Definition~\ref{def:holder} constrains only the highest derivative
$f_x^{(m)}$, the same reduction yields a quadratic-saturation bound. Full proofs of the
results in this subsection are given in Appendix~\ref{app:upper-proofs}.

\paragraph{Orders up to two.}
The key fact is that an action that is optimal at a sampled time cannot become
substantially suboptimal immediately.

\begin{lemma}[Growth after optimizer contact]
\label{lem:contact-below-two}
Fix $0<\beta\le2$, let $u_0=t_0/T$ be an interior sampled time, and let
$f$ be $(\beta,\lambda)$-H\"older with
$f(u_0)=0$ and $f(u_0\pm T^{-1})\ge0$.  For every sampled
$u=t/T$,
\begin{equation}
    f(u)
    \le \theta_\beta\lambda |u-u_0|^\beta,
    \quad
    \theta_\beta:=
    \begin{cases}
        1, & 0<\beta\le1,\\
        2/\beta, & 1<\beta\le2.
    \end{cases}
    \label{eq:contact-below-two}
\end{equation}
\end{lemma}

\paragraph{Proof sketch.}
For $0<\beta\le1$, the claim is the H\"older increment bound (the
Lipschitz bound when $\beta=1$) applied at the zero $u_0$.  For
$1<\beta\le2$, expand $f$ around $u_0$ to the two neighboring sampled
times. Their nonnegative values bound the otherwise unrestricted slope
$f'(u_0)$.  Integrating the $(\beta-1)$-H\"older
modulus of $f'$, which is a Lipschitz modulus when $\beta=2$, then gives
\eqref{eq:contact-below-two} at every sampled point.  The complete argument is
Lemma~\ref{lem:supp-contact-below-two} in Appendix~\ref{app:upper-proofs}.

\begin{lemma}[Minimum phase duration up to order two]
\label{lem:phase-length-below-two}
Fix $0<\beta\le2$ and $\lambda>0$.  For all sufficiently large $T$, every
completed significant phase of length $h$ satisfies
\begin{equation}
    h\ge h_{\beta,\lambda}
    :=
    \left(
        \frac{T^\beta\log T}{2\theta_\beta\lambda}
    \right)^{\!\frac{3}{3\beta+1}},
    \label{eq:phase-length-below-two}
\end{equation}
with $\theta_\beta$ from Lemma~\ref{lem:contact-below-two}.  If
$\lambda=0$, no significant phase is completed.
\end{lemma}

\paragraph{Proof sketch.}
For sufficiently large $T$, a completed phase cannot have length
$h\le2$: because every gap is at most one, the cumulative gap on an
interval $[s_1,s_2]$ of span $s_2-s_1\le2$ is at most three, whereas the unsafe
threshold exceeds three.

Now consider a completed phase $I_i=[\tau_{i-1},\tau_i)$ of length
$h\ge3$ and choose an action $x_0$ that is optimal at
$t_0=\tau_{i-1}+1$. Then $t_0/T$ is an interior sampled time, and
Lemma~\ref{lem:contact-below-two} gives
$\gap_t(x_0)\le\theta_\beta\lambda(h/T)^\beta$ for
$t\in[\tau_{i-1},\tau_i]$.
Because the phase is completed, $x_0$ is unsafe on some subinterval
$[s_1,s_2]$ of span $\ell:=s_2-s_1\le h$, so
$(\log T)\ell^{2/3}\le2\theta_\beta\lambda(h/T)^\beta\ell$.
Using $\ell\le h$ and rearranging gives
$h^{\beta+1/3}\ge T^\beta\log T/(2\theta_\beta\lambda)$,
which proves the claimed bound. If $\lambda=0$, the same arm has zero
gap at every sampled time and cannot become unsafe.

\begin{theorem}[Adaptive upper bound up to order two]
\label{thm:upper-below-two}
For every fixed $0<\beta\le2$, there is a constant $C_\beta>0$ such that every
$\nu\in\cH_T(\beta,\lambda)$ satisfies
\begin{equation}
\E_\nu\!\left[\Reg_T(\mathrm{MDBE})\right]
\le C_\beta\min\Bigl\{T,\;T^{2/3}(\log T)^2
+T^{\frac{2\beta+1}{3\beta+1}}\lambda^{\frac{1}{3\beta+1}}
(\log T)^{2-\frac{1}{3\beta+1}}\Bigr\}.
\label{eq:upper-below-two}
\end{equation}
Up to logarithmic factors, the two terms are $T^{2/3}$ and
$T^{(2\beta+1)/(3\beta+1)}\lambda^{1/(3\beta+1)}$.
MDBE uses neither $\beta$ nor $\lambda$.
\end{theorem}

\paragraph{Proof sketch.}
Every phase except the terminal one is completed, so
Lemma~\ref{lem:phase-length-below-two} gives
$\widetilde L\le1+T/h_{\beta,\lambda}$.  Combining this with
Theorem~\ref{thm:nguyen-phase} and
\eqref{eq:phase-concavity}, and using
$(1+z)^{1/3}\le1+z^{1/3}$, yields
$\E[\Reg_T]\le C(\log T)^2\bigl(T^{2/3}+T h_{\beta,\lambda}^{-1/3}\bigr)$.
Substitution of \eqref{eq:phase-length-below-two} gives
\eqref{eq:upper-below-two}; the deterministic bound $\Reg_T\le T$ supplies
the cap.  At $\beta=1$, the temporal term is
$T^{3/4}\lambda^{1/4}(\log T)^{7/4}$, and at $\beta=2$ it is
$T^{5/7}\lambda^{1/7}(\log T)^{13/7}$.

\begin{figure}[t]
    \centering
    \includegraphics[width=\textwidth]{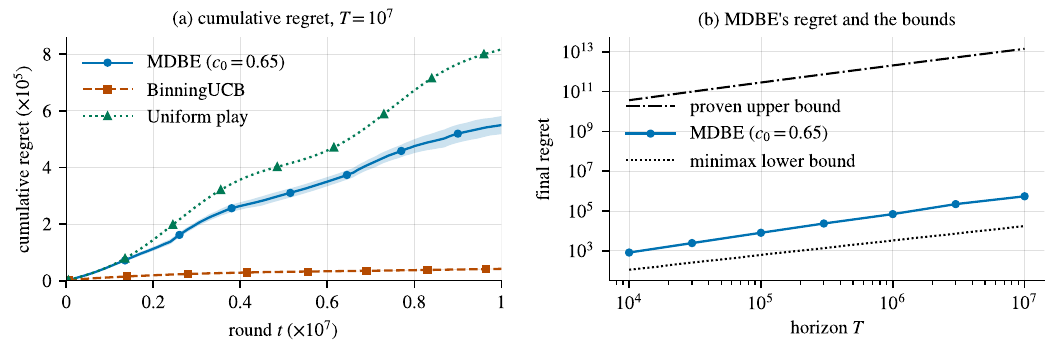}
    \caption{Moving peak, ten runs per horizon. (a) Mean cumulative regret
    at $T=10^7$ (shaded: one standard deviation). (b) Mean final regret of
    MDBE (shaded: 95\% confidence interval) and the bounds of
    Theorems~\ref{thm:minimax-lower} and~\ref{thm:upper-below-two} for
    the class $\cH_T(2,1.44\pi^2)$.}
    \label{fig:moving-peak}
\end{figure}

\paragraph{Quadratic saturation for $\beta>2$.}
For a chosen twice-differentiable witness family, define its uniform curvature
by $M_2:=\sup_{x\in[0,1]}\|f_x''\|_\infty$, where
$\|g\|_\infty:=\sup_{u\in[0,1]}|g(u)|$ is the supremum over normalized time.

\begin{lemma}[Quadratic growth after optimizer contact]
\label{lem:quadratic-contact}
Let $f$ be twice differentiable with $\|f''\|_\infty\le M_2$, and suppose
$f(u_0)=0$ and $f(u_0\pm T^{-1})\ge0$ at an interior sampled time $u_0$.
Then, for every sampled $u=t/T$,
\begin{equation}
    f(u)\le M_2|u-u_0|^2.
    \label{eq:quadratic-contact}
\end{equation}
\end{lemma}

\paragraph{Proof sketch.}
Taylor expansion at the two neighboring sampled times gives
$|f'(u_0)|\le M_2/(2T)$.  A second Taylor expansion at any sampled point,
whose distance from $u_0$ is either zero or at least $T^{-1}$, yields
\eqref{eq:quadratic-contact}.

\begin{lemma}[H\"older regularity controls witness curvature]
\label{lem:holder-controls-curvature}
Fix $\beta>2$, let $m=\lceil\beta\rceil-1\ge2$ be the largest integer
strictly smaller than $\beta$, and suppose
$T\ge2m+1$. Then every witness family
$(f_x)_{x\in[0,1]}$ for an environment in $\cH_T(\beta,\lambda)$ satisfies
\begin{equation}
    \sup_{x\in[0,1]}\|f_x''\|_\infty
    \le C_\beta(1+\lambda),
    \label{eq:curvature-control}
\end{equation}
where $C_\beta>0$ depends only on $\beta$.
\end{lemma}

\paragraph{Proof sketch.}
Fix $x$ and set $a_x=f_x^{(m)}(0)$. Decompose
$f_x=P_x+r_x$, where
$r_x(u):=\int_0^u (u-v)^{m-1}\bigl(f_x^{(m)}(v)-a_x\bigr)\,dv/(m-1)!$.
Since $\beta-m\in(0,1]$, the H\"older condition gives
$|f_x^{(m)}(v)-a_x|\le\lambda$ for all $v\in[0,1]$, and hence
$\|r_x\|_\infty+\|r_x''\|_\infty\le C_\beta\lambda$. Moreover, $P_x^{(m)}\equiv a_x$, so $P_x$ is a polynomial of degree at
most $m$.

Choose $m+1$ uniformly separated sampled times
$z_j=(1+\lfloor j(T-1)/m\rfloor)/T$, $j=0,\ldots,m$. Since $T\ge2m+1$, their separation depends only on $m$. As
$f_x(z_j)\in[0,1]$, the preceding remainder bound implies
$|P_x(z_j)|\le1+C_\beta\lambda$. Lagrange interpolation, or equivalently
norm equivalence on the finite-dimensional space of degree-$m$
polynomials, therefore yields
$\|P_x''\|_\infty\le C_\beta\max_j|P_x(z_j)|\le C_\beta(1+\lambda)$.
Thus $\|f_x''\|_\infty\le\|P_x''\|_\infty+\|r_x''\|_\infty
\le C_\beta(1+\lambda)$. The constants are uniform in $x$, and taking the supremum proves
\eqref{eq:curvature-control}.

\begin{theorem}[Higher-order MDBE upper bound]
\label{thm:upper-higher-order}
For every fixed $\beta>2$, there is a constant $C_\beta>0$ such that every
$\nu\in\cH_T(\beta,\lambda)$ with
$T\ge2\lceil\beta\rceil-1$ satisfies
\begin{equation}
\E_\nu\!\left[\Reg_T(\mathrm{MDBE})\right]
\le C_\beta\min\Bigl\{T,\;T^{2/3}(\log T)^2
+T^{5/7}(1+\lambda)^{1/7}(\log T)^{13/7}\Bigr\}.
\label{eq:upper-higher-order}
\end{equation}
In particular, for fixed $\beta$ and $\lambda$,
$\E[\Reg_T(\mathrm{MDBE})]=\widetilde O_\beta(T^{5/7})$.
\end{theorem}

\paragraph{Proof sketch.}
Lemma~\ref{lem:quadratic-contact} implies that every completed significant
phase has length at least
$h_2:=(T^2\log T/(2M_2))^{3/7}$, with the convention that no phase is completed when $M_2=0$.  Indeed, an
action chosen optimal near the phase start has gap at most
$M_2(h/T)^2$ throughout a phase of length $h$, and making this action unsafe
requires
$2M_2(h/T)^2\ge(\log T)h^{-1/3}$.  Hence
$\widetilde L\le1+T/h_2$.  Theorem~\ref{thm:nguyen-phase} and
\eqref{eq:phase-concavity} give the right-hand side of
\eqref{eq:upper-higher-order} with $M_2^{1/7}$ in place of
$(1+\lambda)^{1/7}$.  Lemma~\ref{lem:holder-controls-curvature} then yields
the stated bound.

The additive $1$ in \eqref{eq:upper-higher-order} is essential because
$\lambda$ constrains only $f_x^{(m)}$: for example, a gap that is quadratic
in time has $\lambda=0$ but nonzero curvature.

\paragraph{H\"older rewards on $[0,1]^p$.}
The contact and curvature lemmas concern a single gap witness, so the
action space enters only through the stationary rate $h^{2/3}$ in
Definition~\ref{def:unsafe} and Theorem~\ref{thm:nguyen-phase}.
Appendix~\ref{app:multidim} replaces it by a rate of order $h^{\gamma}$,
with $\gamma=(p+\alpha)/(p+2\alpha)$, for rewards on $[0,1]^p$ that are
$(\alpha,\kappa)$-H\"older in the action (exponent $\alpha\le1$,
coefficient $\kappa$), and the MDBE variant that combines the modifications of
\citet[App.~G]{Nguyen2025}, which also needs
$\kappa$ and $\alpha$. Assuming the
analogue of Theorem~\ref{thm:nguyen-phase} for this variant, it derives
the resulting rates for every $\beta>0$; for $p=\alpha=\kappa=1$ they are
those of Theorems~\ref{thm:upper-below-two}
and~\ref{thm:upper-higher-order}.

\section{Empirical Evaluation}
\label{sec:experiment}

We run MDBE on the moving peak of Section~\ref{sec:setting} with $A=1/2$
and $x^\star(u)=\frac12+0.4\sin(2\pi u)$, against uniform play and
BinningUCB, the baseline of \citet{Nguyen2025}, which plays the best of
$\lfloor(T/\log T)^{1/3}\rfloor$ bins by an upper confidence index and
never restarts. With the eviction constant $c_0\approx20$ of its analysis, MDBE
evicts no bin on stationary peaks, so we tune $c_0$ there: the smallest
$c_0$ on a grid of step $0.05$ whose estimated false-restart probability at $T=10^7$
is below $0.1$ is $c_0=0.65$. MDBE's regret is then within $2\%$ of that of
uniform play up to $T=10^5$ and $0.67$ times it at $T=10^7$
(Figure~\ref{fig:moving-peak}a). BinningUCB attains lower regret at every
horizon we tested but, unlike MDBE, has no guarantee under drift. MDBE's
regret lies between our two bounds (Figure~\ref{fig:moving-peak}b).
Appendix~\ref{app:reproducibility} gives the full protocol, the tuning of
$c_0$, per-horizon results with confidence intervals and paired tests, and
the computation of both bounds. The code is available at
\url{https://github.com/magnetar-iiith/MAB/tree/main/NonStationaryBandits/HolderSmoothness}.

\section{Conclusion}
\label{sec:conclusion}

We studied non-stationary continuum-armed bandits combining spatial
Lipschitz structure with temporally H\"older-smooth suboptimality gaps.
For every $0<\beta\le2$, we showed that the MDBE algorithm achieves
$\widetilde O_\beta\bigl(T^{2/3}+T^{\frac{2\beta+1}{3\beta+1}}
\lambda^{\frac{1}{3\beta+1}}\bigr)$
dynamic regret, matching our minimax lower bound up to logarithmic
factors. The key analytical step is to translate optimizer contact into
a smoothness-dependent minimum duration for every completed significant
phase. For every fixed $\beta>2$, uniform curvature control similarly
yields the higher-order MDBE guarantee
$\widetilde O_\beta\!\left(
T^{2/3}+T^{5/7}(1+\lambda)^{1/7}
\right)$.
These results show that an algorithm designed for arbitrary significant
shifts automatically exploits gradual gap drift. On a moving peak, MDBE's
regret falls to two thirds of that of uniform play at $T=10^7$, while a UCB
baseline without guarantees under drift attains lower regret at testable horizons.
Sharpening the higher-order characterization and extending the analysis to general metric
action spaces are natural directions for future work.

\bibliographystyle{plainnat}
\bibliography{references}

\appendix
\numberwithin{equation}{section}
\section*{Appendices}
\addcontentsline{toc}{section}{Appendices}

These appendices contain (i) a complete mathematical specification of the
Multi-Depth Bin Elimination (MDBE) policy of \citet{Nguyen2025} used in the
paper, (ii) the full proofs omitted from the main text, and (iii) the
experimental and computational details needed to reproduce the moving-peak
study of Section~\ref{sec:experiment}. All notation agrees with the main text.

\paragraph{Guide to the appendices.}
Table~\ref{tab:supp-notation} summarizes the notation of the paper. Section~\ref{app:mdbe} specifies MDBE and records the imported
phase-wise guarantee. Section~\ref{app:upper-proofs} gives the full upper-bound
proofs, Section~\ref{app:lower-proof} proves the minimax lower bound, and
Section~\ref{app:reproducibility} provides the experimental and computational
details. Section~\ref{app:multidim} extends the upper bounds to $[0,1]^p$.

\begin{table}[tp]
\centering
{\footnotesize
\begin{tabular}{@{}
p{0.135\textwidth}
p{0.325\textwidth}
p{0.155\textwidth}
p{0.30\textwidth}
@{}}
\toprule
\textbf{Symbol} & \textbf{Meaning}
& \textbf{Symbol} & \textbf{Meaning} \\
\midrule

\multicolumn{4}{@{}l}{\textit{Bandit model and temporal regularity}}\\

$T,[T],t$
& Horizon, set $\{1,\ldots,T\}$, and round index.
&
$\cA=[0,1],x$
& Continuum action space and an action.
\\

$X_t,Y_t$
& Action and reward at round $t$.
&
$\cF_{t-1}$
& Interaction history before round $t$.
\\

$\mu_t(x),\mu_t^\star$
& Mean reward; optimal mean $\sup_{x\in\cA}\mu_t(x)$ (attained).
&
$x_t^\star$
& An action attaining $\mu_t^\star$.
\\

$\gap_t(x)$
& Absolute gap $\mu_t^\star-\mu_t(x)$.
&
$\Reg_T$
& Dynamic regret $\sum_{t=1}^T\gap_t(X_t)$.
\\

$\E,\E_\nu$
& Expectation, under environment $\nu$ if given.
&
$\pi,\nu$
& Learner policy; environment.
\\

$\beta,\lambda$
& H\"older exponent (order) and coefficient.
&
$m$
& $\lceil\beta\rceil-1$, the largest integer $<\beta$.
\\

$f_x$
& Gap witness satisfying $f_x(t/T)=\gap_t(x)$.
&
$\cH_T(\beta,\lambda)$
& Spatially Lipschitz H\"older gap class.
\\

$M_2$
& Uniform witness curvature
$\sup_x\|f_x''\|_\infty$, where
$\|g\|_\infty:=\sup_{u\in[0,1]}|g(u)|$.
&
$O_\beta,\widetilde O_\beta$
& $\beta$-dependent constants; $\widetilde O_\beta$ hides logs.
\\

$u=t/T$
& Sampled time; interior if $1<t<T$.
&
$\theta_\beta$
& Constant of Lemma~\ref{lem:contact-below-two}.
\\

$(\beta,\lambda)$-H\"older
& $f^{(m)}$ satisfies~\eqref{eq:holder}.
&
H\"older coefficient
& Smallest such $\lambda$.
\\

\midrule
\multicolumn{4}{@{}l}{\textit{Significant phases and MDBE}}\\

$\tau_i,I_i,h_i,\widetilde L$
& Phase endpoints, phases, phase lengths, and number of phases.
&
$[s_1,s_2],\ell$
& Interval used in the unsafe-action and eviction tests; its span
$\ell=s_2-s_1$.
\\

$h_{\beta,\lambda},h_2$
& Minimum lengths of a completed phase
(Lemma~\ref{lem:supp-phase-below-two}, Theorem~\ref{thm:supp-upper-higher}).
&
$a\vee b$
& $\max\{a,b\}$.
\\

$d,\cT_d$
& Dyadic depth and depth-$d$ partition of $[0,1]$.
&
$B,B'$
& Dyadic bins; $B'$ is typically a comparator or descendant.
\\

$\Children(B,d')$
& Depth-$d'$ descendants of bin $B$.
&
$\cB_t(d)$
& Active depth-$d$ bins at round $t$.
\\

$\cB_{[s_1,s_2]}(d)$
& Bins active throughout $[s_1,s_2]$.
&
$\mu_t(B),\delta_t(B',B)$
&  Bin mean and relative bin gap
$\mu_t(B')-\mu_t(B)$.
\\

$p_t(B)$
& Conditional probability of sampling from bin $B$.
&
$\widehat\mu_t(B),
\widehat\delta_t(B',B)$
&  Importance-weighted reward and relative-gap estimators.
\\

$n,\bar d,\sigma_{n,\bar d}$
& Episode index, master depth (block index), and block starting round.
&
$D_t,S_d,E_d$
& Active replay depths and replay start and end times.
\\

$R_{s,d}$
& Indicator that a depth-$d$ replay starts at round $s$.
&
$\cB_{\MASTER}(\bar d)$
& Master bins surviving in the current depth-$\bar d$ block.
\\

$\1\{\cdot\}$
& Indicator function.
&
$\Ber,\Unif$
& Bernoulli and uniform distributions.
\\

\midrule
\multicolumn{4}{@{}l}{\textit{Lower-bound construction}}\\

$\varepsilon$
& Spatial scale (tent radius $2\varepsilon$; cube side in Section~\ref{app:multidim}).
&
$N,J,j,\nu_j$
& Number of tents, hidden index, tent index, and the
environment with $J=j$.
\\

$x_j,g_j$
& Tent center and tent function.
&
$q_t,\bar q,H$
& Envelope (tent height at round $t$), its bound, and
bump amplitude.
\\

$h,b_{\max}$
& Phase length (block length in Section~\ref{app:lower-proof}); number of
complete blocks.
&
$\KL,\TV$
& Kullback--Leibler divergence and total variation.
\\

$\varphi_k,L_\beta$
& Polynomial bump $(4y(1-y))^k$, $k=\lceil\beta\rceil$, and $L_\beta=4^kk!$.
&
$Q,S,\xi,\xi_N,\rho$
& Block sums $\sum q_t$ and $\sum q_t^2$, $(1-4\bar q^2)^{-1}$,
$N^2/(N^2-1)$, and $\frac78-\sqrt{2/63}$.
\\

$\bar\varphi_r(h),\Phi_k,\Phi_k^-$
& Midpoint averages of $\varphi_k^r$, $\int_0^1\varphi_k$, and a lower
bound on $\bar\varphi_1(h)$.
&
$G_j$
& Tent mass $\sum_tq_tg_j(X_t)$ collected in a block.
\\

$c,C,c_\beta,C_\beta$
& Generic positive constants; subscripted ones depend only on $\beta$.
&
$c_1,\ldots,c_5$
& Constants of Lemma~\ref{lem:hidden-tent-block}. \\

\midrule
\multicolumn{4}{@{}l}{\textit{Experiments (Section~\ref{app:reproducibility})}}\\

$A,x^\star(\cdot)$
& Curvature and trajectory of the moving peak.
&
$c_0,c_{\mathrm{UCB}}$
& MDBE eviction constant and BinningUCB exploration constant.
\\

\midrule
\multicolumn{4}{@{}l}{\textit{Extension to $[0,1]^p$
(Section~\ref{app:multidim})}}\\

$p,\|\cdot\|$
& Dimension of $[0,1]^p$; Euclidean norm.
&
$\alpha,\kappa$
& Spatial H\"older exponent and coefficient.
\\

$\gamma,\kappa',\eta$
& $\frac{p+\alpha}{p+2\alpha}$, $\kappa^{p/(p+2\alpha)}$, and
$\beta+1-\gamma$.
&
$\cH_T^p(\cdot)$
& The class $\cH_T^p(\beta,\lambda;\alpha,\kappa)$.
\\

\bottomrule
\end{tabular}
}
\caption{Notation used throughout the paper.
Variables local to a single proof are defined where they are used.}
\label{tab:supp-notation}
\end{table}

\section{Complete Specification of MDBE}
\label{app:mdbe}

This section gives a self-contained mathematical specification of the MDBE
policy of \citet{Nguyen2025}, using the notation of the main text. The
presentation combines the definitions surrounding Algorithms~1--2 and the
full pseudocode in Appendix~B of that paper. Three pieces of control flow
that are implicit in the source pseudocode are made explicit below: after
the deepest available bin is reached, the action is drawn uniformly from
that bin; an episode restart returns to the first block; and all evictions
of a round are decided from the active sets of that round and take effect
at its end. The first two clarifications do not change the policy. The
third follows the definition of the eviction time in Remark~2 of
\citet{Nguyen2025}; their pseudocode updates the active sets inside the
eviction loop and leaves the order of evictions within a round open. Our
implementation (Section~\ref{app:reproducibility}) follows this
specification. We write $n$, $\bar d$, and $\sigma_{n,\bar d}$ for the
episode index, the block index (which is also the master depth), and the
first round of a block, which \citet{Nguyen2025} denote by $l$, $m$, and
$\tau_{l,m}$; here $m$ is the H\"older integer $\lceil\beta\rceil-1$ and
$\tau_i$ is a significant shift. The symbols $d$, $\cT_d$, $D_t$,
$\cB_t(d)$, $\cB_{[s_1,s_2]}(d)$, $\cB_{\MASTER}(\cdot)$, $R_{s,d}$,
$p_{s,d}$, and $c_0$ are theirs.

\subsection{Dyadic bins, estimators, and the eviction test}

For every depth $d\in\{0,1,\ldots\}$, let $\cT_d$ be the dyadic partition of
$[0,1]$ into $2^d$ intervals of width $2^{-d}$. We take all bins to be
left-closed and right-open, except for the rightmost bin, which contains
$1$; hence every action belongs to a unique bin at each depth. For
$B\in\cT_d$ and $d'>d$, define
\[
  \Children(B,d'):=\{B'\in\cT_{d'}:B'\subseteq B\}.
\]
The mean reward and relative gap of bins are
\begin{align*}
 \mu_t(B)&:=\frac{1}{|B|}\int_B\mu_t(x)\,dx,\\
 \delta_t(B',B)&:=\mu_t(B')-\mu_t(B).
\end{align*}
As in \citet{Nguyen2025} and \citet{suk2025adaptive}, $\delta$ with two
arguments is a relative gap, and with one argument it is the absolute gap
$\gap_t(x)=\mu_t^\star-\mu_t(x)$.
At round $t$, let $p_t(B):=\Pr(X_t\in B\mid\cF_{t-1})$. The
importance-weighted estimates are
\begin{equation}
\begin{aligned}
 \widehat\mu_t(B)
 &:=\frac{Y_t}{p_t(B)}\1\{X_t\in B\},\\
 \widehat\delta_t(B',B)
 &:=\widehat\mu_t(B')-\widehat\mu_t(B),
\end{aligned}
\label{eq:supp-iw-estimator}
\end{equation}
with the convention that the expression is evaluated only for active bins,
for which $p_t(B)>0$.

Let $\cB_t(d)\subseteq\cT_d$ be the active bins at depth $d$ at round $t$.
For an interval $[s_1,s_2]$, write
\begin{equation*}
 \cB_{[s_1,s_2]}(d):=\bigcap_{r=s_1}^{s_2}\cB_r(d)
\end{equation*}
for the bins that remain active throughout the interval. Fix the universal
constant $c_0>0$ used by MDBE. During a replay at depth $d$, an active bin
$B\in\cB_t(d)$ is evicted whenever there are
$[s_1,s_2]\subseteq[S_d,t]$ and
$B'\in\cB_{[s_1,s_2]}(d)$ such that
\begin{equation}
 \sum_{r=s_1}^{s_2}\widehat\delta_r(B',B)
 >c_0\log(T)
 \sqrt{\bigl((s_2-s_1)2^d\bigr)\vee4^d}
 +\frac{4(s_2-s_1)}{2^d}.
 \label{eq:supp-eviction}
\end{equation}
Here $S_d$ is the start time of the currently active replay at depth $d$,
and $a\vee b:=\max\{a,b\}$.
When $B\in\cT_d$ is evicted, every active descendant of $B$ at every active
depth $d'\ge d$ is removed as well. Following Remark~2 of
\citet{Nguyen2025}, all evictions of round $t$ are decided from the sets
$\cB_t(\cdot)$ of that round and take effect at its end
(Algorithm~\ref{alg:supp-eviction}). At the master depth $\bar d$ of the
current block (Section~\ref{app:mdbe-replay}), evictions are
permanent for the current block through the set $\cB_{\MASTER}(\bar d)$.

\subsection{Replay schedule and sampling rule}
\label{app:mdbe-replay}

Episode $n$ consists of blocks $\bar d=1,2,\ldots$. A depth-$\bar d$ block starts
at $\sigma_{n,\bar d}$ and has nominal length $8^{\bar d}$. Its master partition is
$\cT_{\bar d}$. In addition to the master replay at depth $\bar d$, a replay at a
coarser depth $d<\bar d$ may start at a round $s$ satisfying
$s-\sigma_{n,\bar d}\equiv0\pmod{8^d}$. Independently for each eligible pair
$(s,d)$, MDBE draws
\begin{equation}
 R_{s,d}\sim\Ber(p_{s,d}),
 \qquad
 p_{s,d}:=\sqrt{\frac{8^d}{s-\sigma_{n,\bar d}}}.
 \label{eq:supp-replay-probability}
\end{equation}
If $R_{s,d}=1$, the replay is active for the rounds
$s,s+1,\ldots,s+8^d-1$, unless the block or episode ends first.

At each round, the policy starts at the coarsest active depth and repeatedly
selects a surviving child uniformly among the active children compatible
with the previously selected bin. At the deepest active depth, it draws the
action uniformly from the selected bin. This defines the conditional bin
probabilities $p_t(B)$ used in~\eqref{eq:supp-iw-estimator}.

\begin{algorithm}[p]
\caption{MDBE: Multi-Depth Bin Elimination (complete policy)}
\label{alg:supp-mdbe}
\small
\begin{algorithmic}[1]
\Require Horizon $T$ and the spatial Lipschitz constant (equal to $1$ in~\eqref{eq:spatial})
\State $t\gets1$; $n\gets1$
\While{$t\le T$}
  \State $\bar d\gets1$; $\textsc{Restart}\gets\mathrm{false}$
  \While{$t\le T$ and $\textsc{Restart}=\mathrm{false}$}
    \State $\sigma_{n,\bar d}\gets t$; $\cB_{\MASTER}(\bar d)\gets\cT_{\bar d}$;
           $D_t\gets\{\bar d\}$
    \State $S_{\bar d}\gets\sigma_{n,\bar d}$; $E_{\bar d}\gets\sigma_{n,\bar d}+8^{\bar d}$;
           $\cB_t(\bar d)\gets\cT_{\bar d}$
    \For{$d=0,\ldots,\bar d-1$}
      \State $R_{\sigma_{n,\bar d},d}\gets0$; $S_d\gets\varnothing$;
             $E_d\gets\varnothing$; $\cB_t(d)\gets\varnothing$
    \EndFor
    \For{$s=\sigma_{n,\bar d}+1,\ldots,
               \min\{T,\sigma_{n,\bar d}+8^{\bar d}-1\}$}
      \For{$d=0,\ldots,\bar d-1$}
        \If{$s-\sigma_{n,\bar d}\equiv0\pmod{8^d}$}
          \State draw
          $R_{s,d}\sim\Ber\!\left(\sqrt{8^d/(s-\sigma_{n,\bar d})}\right)$
        \Else
          \State $R_{s,d}\gets0$
        \EndIf
      \EndFor
    \EndFor
    \State $\textsc{Shift}\gets\mathrm{false}$
    \While{$t\le T$, $t<\sigma_{n,\bar d}+8^{\bar d}$, and
           $\textsc{Shift}=\mathrm{false}$}
      \For{each $d\in D_t\setminus\{\bar d\}$ with $E_d=t$}
        \State $D_t\gets D_t\setminus\{d\}$;
               $\cB_t(d)\gets\varnothing$
      \EndFor
      \For{$d=0,\ldots,\bar d-1$}
        \If{$R_{t,d}=1$}
          \State $D_t\gets D_t\cup\{d\}$; $S_d\gets t$;
                 $E_d\gets t+8^d$; $\cB_t(d)\gets\cT_d$
        \EndIf
      \EndFor
      \State $X_t\gets
      \Call{HierarchicalSample}{D_t,(\cB_t(d))_{d\in D_t}}$
      \State play $X_t$ and observe $Y_t$
      \State set $\widehat\mu_t(B)\gets0$ for every active bin $B$
      \For{each $d\in D_t$ for which an active bin
             $B_d(X_t)\ni X_t$ exists}
        \State compute $p_t(B_d(X_t))$ from the sampling probabilities and set
        $\widehat\mu_t(B_d(X_t))\gets Y_t/p_t(B_d(X_t))$
      \EndFor
      \State form $\widehat\delta_t(B',B)$ by~\eqref{eq:supp-iw-estimator}
      \State $\Call{Evict}{t,\bar d,D_t,(S_d)_{d\in D_t},
      (\cB_r(d))_{r\le t,d\in D_t}}$
      \State $\cB_{\MASTER}(\bar d)\gets
      \cB_{\MASTER}(\bar d)\cap\cB_t(\bar d)$
      \If{$\cB_{\MASTER}(\bar d)=\varnothing$}
        \State $\sigma_{n,\bar d+1}\gets t+1$;
               $\textsc{Shift}\gets\mathrm{true}$
      \EndIf
      \State $t\gets t+1$
      \State carry the surviving active-bin sets forward to round $t$
    \EndWhile
    \If{$\textsc{Shift}=\mathrm{true}$}
      \State $n\gets n+1$; $\textsc{Restart}\gets\mathrm{true}$
      \Comment{restart at block $\bar d=1$}
    \Else
      \State $\bar d\gets \bar d+1$
      \Comment{the preceding block ended naturally}
    \EndIf
  \EndWhile
\EndWhile
\end{algorithmic}
\end{algorithm}

\begin{algorithm}[tb]
\caption{Hierarchical sampling}
\label{alg:supp-hierarchical-sampling}
\begin{algorithmic}[1]
\Function{HierarchicalSample}{$D,(\cB(d))_{d\in D}$}
  \State $d_0\gets\min D$; draw
         $B_{\mathrm{parent}}\sim\Unif(\cB(d_0))$
  \For{$d\in\operatorname{Sort}(D\setminus\{d_0\})$}
    \State $\cC\gets\Children(B_{\mathrm{parent}},d)\cap\cB(d)$
    \If{$\cC=\varnothing$}
      \State draw $x\sim\Unif(B_{\mathrm{parent}})$; \Return $x$
    \Else
      \State draw $B_{\mathrm{child}}\sim\Unif(\cC)$
      \State $B_{\mathrm{parent}}\gets B_{\mathrm{child}}$
    \EndIf
  \EndFor
  \State draw $x\sim\Unif(B_{\mathrm{parent}})$; \Return $x$
\EndFunction
\end{algorithmic}
\end{algorithm}

\begin{algorithm}[tb]
\caption{Eviction and descendant removal}
\label{alg:supp-eviction}
\begin{algorithmic}[1]
\Procedure{Evict}{$t,\bar d,D,(S_d)_{d\in D},(\cB_r(d))_{r\le t,d\in D}$}
  \For{$d\in D$}
    \State $\cE_d\gets\varnothing$
    \For{$B\in\cB_t(d)$}
      \If{there exist $S_d\le s_1<s_2\le t$ and
           $B'\in\cB_{[s_1,s_2]}(d)$ satisfying~\eqref{eq:supp-eviction}}
        \State $\cE_d\gets\cE_d\cup\{B\}$
      \EndIf
    \EndFor
  \EndFor
  \Comment{all tests use the sets $\cB_t(\cdot)$ of round $t$}
  \For{$d\in D$ and $B\in\cE_d$}
    \For{$d'\in D\cap\{d,d+1,\ldots,\bar d\}$}
      \State $\cB_t(d')\gets\cB_t(d')\setminus
      \{C\in\cT_{d'}:C\subseteq B\}$
    \EndFor
  \EndFor
\EndProcedure
\end{algorithmic}
\end{algorithm}

\subsection{Significant phases and the imported guarantee}

As in Definition~\ref{def:unsafe}, an action $x$ is \emph{unsafe} on an
interval $[s_1,s_2]$ with $s_1<s_2$ if
\begin{equation}
 \sum_{t=s_1}^{s_2}\gap_t(x)
 \ge (\log T)(s_2-s_1)^{2/3}.
 \label{eq:supp-unsafe}
\end{equation}
The significant phases of Definition~\ref{def:phases} are the consecutive
intervals obtained by ending a phase at the first time by which every action
has become unsafe on some subinterval since the start of that phase. Let
$I_1,\ldots,I_{\widetilde L}$ be these phases and let
$h_i:=|I_i|$ denote their lengths.

\begin{theorem}[Phase-wise MDBE guarantee; Theorem~\ref{thm:nguyen-phase} restated]
\label{thm:supp-nguyen-phase}
There is a universal constant $C>0$ such that
\begin{equation}
 \E[\Reg_T(\mathrm{MDBE})]
 \le C(\log T)^2
 \sum_{i=1}^{\widetilde L}h_i^{2/3}.
 \label{eq:supp-nguyen-phase}
\end{equation}
MDBE requires the horizon $T$ but uses neither $\beta$ nor $\lambda$.
\end{theorem}

The theorem above is the only imported regret result used in the new upper
bounds. All subsequent arguments concern the consequences of H\"older gap
regularity for the phase lengths.

\section{Full Proofs of the MDBE Upper Bounds}
\label{app:upper-proofs}

\subsection{Growth after optimizer contact up to order two}

\begin{lemma}[Growth after optimizer contact; Lemma~\ref{lem:contact-below-two} restated]
\label{lem:supp-contact-below-two}
Fix $0<\beta\le2$. Let $f:[0,1]\to\R$ be $(\beta,\lambda)$-H\"older,
that is, $m$-times differentiable with $f^{(m)}$ satisfying~\eqref{eq:holder}. Suppose $u_0=t_0/T$ is an interior sampled time,
$f(u_0)=0$, and $f(u_0\pm T^{-1})\ge0$. Then every sampled
$u=t/T$ satisfies
\begin{equation}
 f(u)\le \theta_\beta\lambda|u-u_0|^\beta,
 \qquad
 \theta_\beta:=
 \begin{cases}
 1, & 0<\beta\le1,\\
 2/\beta, & 1<\beta\le2.
 \end{cases}
 \label{eq:supp-contact-below-two}
\end{equation}
If $\lambda=0$, then $f$ vanishes at every sampled time.
\end{lemma}

\begin{proof}
For $0<\beta\le1$, Definition~\ref{def:holder} has $m=0$, and the claim follows
directly from $f(u_0)=0$ and
$|f(u)-f(u_0)|\le\lambda|u-u_0|^\beta$; when $\beta=1$ this is the
$\lambda$-Lipschitz bound. This gives $\theta_\beta=1$.

Now let $1<\beta\le2$, so that $m=1$. The derivative $f'$ is
$(\beta-1)$-H\"older with coefficient $\lambda$; when $\beta=2$ it is
$\lambda$-Lipschitz. With $a=f'(u_0)$, the integral remainder gives
\begin{equation}
 \left|f(u)-a(u-u_0)\right|
 \le\frac{\lambda}{\beta}|u-u_0|^\beta
 \label{eq:supp-first-order-remainder}
\end{equation}
for every $u\in[0,1]$. Applying this at $u=u_0\pm T^{-1}$ and
using nonnegativity at both neighboring sampled times yields
$|a|\le(\lambda/\beta)T^{1-\beta}$. If $u\ne u_0$ is sampled, then
$|u-u_0|\ge T^{-1}$, so $T^{1-\beta}\le|u-u_0|^{\beta-1}$,
and~\eqref{eq:supp-first-order-remainder} gives
\[
 f(u)
 \le |a|\,|u-u_0|+\frac{\lambda}{\beta}|u-u_0|^\beta
 \le\frac{2\lambda}{\beta}|u-u_0|^\beta
 =\theta_\beta\lambda|u-u_0|^\beta.
\]
This proves~\eqref{eq:supp-contact-below-two}. When $\lambda=0$, the same
arguments force zero at every sampled time.
\end{proof}

\subsection{Minimum phase duration up to order two}

\begin{lemma}[Minimum phase duration up to order two; Lemma~\ref{lem:phase-length-below-two} restated]
\label{lem:supp-phase-below-two}
Fix $0<\beta\le2$ and $\lambda>0$. For all sufficiently large $T$
($T\ge21$ suffices), every completed significant phase has length
\begin{equation}
 h\ge h_{\beta,\lambda}:=
 \left(
 \frac{T^\beta\log T}{2\theta_\beta\lambda}
 \right)^{\frac{3}{3\beta+1}},
 \label{eq:supp-phase-below-two}
\end{equation}
where $\theta_\beta$ is the constant of
Lemma~\ref{lem:supp-contact-below-two}.
If $\lambda=0$, no significant phase can be completed.
\end{lemma}

\begin{proof}
Let $I_i=[\tau_{i-1},\tau_i)$ be a completed phase and let
$h=\tau_i-\tau_{i-1}$. Since $T\ge21$ gives
$\log T>3$, $h\le2$ is impossible: on any interval with span
$\ell=s_2-s_1\le2$, the cumulative gap is at most $\ell+1\le3$, whereas the
unsafe threshold is $(\log T)\ell^{2/3}>3$. Thus $h\ge3$.

Set $t_0:=\tau_{i-1}+1$ and choose
$x_0\in\argmax_x\mu_{t_0}(x)$. The sampled time $u_0=t_0/T$ is interior,
and the gap witness $f_{x_0}$ satisfies
\[
 f_{x_0}(u_0)=0,
 \qquad
 f_{x_0}(u_0\pm T^{-1})\ge0,
\]
because all sampled gaps are nonnegative. By
Lemma~\ref{lem:supp-contact-below-two}, for every $t\in[\tau_{i-1},\tau_i]$,
\begin{equation}
 \gap_t(x_0)
 =f_{x_0}(t/T)
 \le \theta_\beta\lambda\left(\frac{h}{T}\right)^\beta.
 \label{eq:supp-uniform-phase-gap}
\end{equation}
The phase is completed at $\tau_i$, so the definition of a significant
shift ensures that $x_0$ is unsafe on some interval
$[s_1,s_2]\subseteq[\tau_{i-1},\tau_i]$. Put $\ell:=s_2-s_1\in\{1,\ldots,h\}$. Using
\eqref{eq:supp-uniform-phase-gap} and $\ell+1\le2\ell$,
\[
 (\log T)\ell^{2/3}
 \le\sum_{t=s_1}^{s_2}\gap_t(x_0)
 \le2\theta_\beta\lambda\left(\frac{h}{T}\right)^\beta\ell.
\]
Consequently,
\[
 2\theta_\beta\lambda\frac{h^\beta}{T^\beta}
 \ge(\log T)\ell^{-1/3}
 \ge(\log T)h^{-1/3}.
\]
Rearranging proves~\eqref{eq:supp-phase-below-two}.

If $\lambda=0$, Lemma~\ref{lem:supp-contact-below-two} implies that the arm
$x_0$ has zero gap at every sampled time in $[\tau_{i-1},\tau_i]$. It
cannot be unsafe,
so the phase cannot be completed.
\end{proof}

\subsection{Adaptive upper bound up to order two}

\begin{theorem}[Adaptive upper bound up to order two; Theorem~\ref{thm:upper-below-two} restated]
\label{thm:supp-upper-below-two}
For every fixed $0<\beta\le2$, there is $C_\beta>0$ such that every
$\nu\in\cH_T(\beta,\lambda)$ satisfies
\begin{equation}
 \E_\nu[\Reg_T(\mathrm{MDBE})]
 \le C_\beta\min\Bigl\{T,\;T^{2/3}(\log T)^2
 +T^{\frac{2\beta+1}{3\beta+1}}
 \lambda^{\frac{1}{3\beta+1}}
 (\log T)^{2-\frac{1}{3\beta+1}}\Bigr\}.
 \label{eq:supp-upper-below-two}
\end{equation}
Up to logarithmic factors, the two terms are $T^{2/3}$ and
$T^{(2\beta+1)/(3\beta+1)}\lambda^{1/(3\beta+1)}$.
MDBE uses neither $\beta$ nor $\lambda$.
\end{theorem}

\begin{proof}
Let $h_{\beta,\lambda}$ be as in~\eqref{eq:supp-phase-below-two}. Every
significant phase except the terminal phase is completed. Therefore
\[
 \widetilde L-1\le\frac{T}{h_{\beta,\lambda}},
 \qquad
 \widetilde L\le1+\frac{T}{h_{\beta,\lambda}}.
\]
Concavity of $z\mapsto z^{2/3}$ gives
\[
 \sum_{i=1}^{\widetilde L}h_i^{2/3}
 \le\widetilde L^{1/3}T^{2/3}.
\]
Combining this with~\eqref{eq:supp-nguyen-phase} and
$(1+z)^{1/3}\le1+z^{1/3}$ yields
\begin{align*}
 \E[\Reg_T(\mathrm{MDBE})]
 &\le C(\log T)^2T^{2/3}
 \left(1+\frac{T}{h_{\beta,\lambda}}\right)^{1/3}\\
 &\le C(\log T)^2
 \left(T^{2/3}+T h_{\beta,\lambda}^{-1/3}\right).
\end{align*}
For $\lambda>0$,
\[
 h_{\beta,\lambda}^{-1/3}
 =(2\theta_\beta)^{\frac{1}{3\beta+1}}
 \left(\frac{\lambda}{T^\beta\log T}\right)^{\frac{1}{3\beta+1}},
\]
so the second term is exactly the temporal term in
\eqref{eq:supp-upper-below-two}. If $\lambda=0$, there is only one phase and
the same display reduces to $C T^{2/3}(\log T)^2$. Finally,
$\Reg_T\le T$ deterministically because every instantaneous gap belongs to
$[0,1]$.
\end{proof}

\subsection{Quadratic growth after optimizer contact}

\begin{lemma}[Quadratic growth after optimizer contact; Lemma~\ref{lem:quadratic-contact} restated]
\label{lem:supp-quadratic-contact}
Let $f$ be twice differentiable with $\|f''\|_\infty\le M_2$. Suppose
$f(u_0)=0$ and $f(u_0\pm T^{-1})\ge0$ at an interior sampled time $u_0$.
Then every sampled $u=t/T$ satisfies
\begin{equation}
 f(u)\le M_2|u-u_0|^2.
 \label{eq:supp-quadratic-contact}
\end{equation}
\end{lemma}

\begin{proof}
Let $a=f'(u_0)$. Since $|f''|\le M_2$, the mean-value
theorem implies that $f'$ is $M_2$-Lipschitz. Therefore, for every
$u\in[0,1]$,
\begin{equation*}
 \left|f(u)-a(u-u_0)\right|\le\frac{M_2}{2}|u-u_0|^2.
\end{equation*}
Applying this at $u=u_0\pm T^{-1}$, and using the nonnegativity of $f$ at
the two neighboring sampled times, gives $|a|\le M_2/(2T)$. If $u=u_0$
the claim is immediate. Otherwise, since $u$ is sampled,
$|u-u_0|\ge T^{-1}$, and
\[
 f(u)
 \le |a|\,|u-u_0|+\frac{M_2}{2}|u-u_0|^2
 \le M_2|u-u_0|^2.
\]
This proves~\eqref{eq:supp-quadratic-contact}.
\end{proof}

\subsection{H\"older regularity controls witness curvature}

\begin{lemma}[H\"older regularity controls witness curvature; Lemma~\ref{lem:holder-controls-curvature} restated]
\label{lem:supp-curvature}
Fix $\beta>2$, put $m=\lceil\beta\rceil-1\ge2$, the largest integer
strictly smaller than $\beta$, and suppose
$T\ge2m+1$. Every witness family $(f_x)_{x\in[0,1]}$ of an environment
in $\cH_T(\beta,\lambda)$ satisfies
\begin{equation}
 \sup_{x\in[0,1]}\|f_x''\|_\infty\le C_\beta(1+\lambda),
 \label{eq:supp-curvature}
\end{equation}
where $C_\beta>0$ depends only on $\beta$.
\end{lemma}

\begin{proof}
Fix an action $x$, write $f:=f_x$ for its witness, and set
$a:=f^{(m)}(0)$. Define
\begin{equation}
 r(u):=\frac{1}{(m-1)!}\int_0^u
 (u-v)^{m-1}\bigl(f^{(m)}(v)-a\bigr)\,dv.
 \label{eq:supp-remainder-def}
\end{equation}
Since $\beta-m\in(0,1]$, the H\"older condition gives
$|f^{(m)}(v)-a|\le\lambda v^{\beta-m}\le\lambda$ for every $v\in[0,1]$.
Consequently,
\begin{equation}
 \|r\|_\infty\le\frac{\lambda}{m!},
 \qquad
 \|r''\|_\infty\le C_m\lambda.
 \label{eq:supp-remainder-bounds}
\end{equation}
To justify the second bound and identify the polynomial component,
differentiate~\eqref{eq:supp-remainder-def} $m-1$ times. Absolute
continuity gives
\begin{align*}
 r^{(m-1)}(u)
 &=\int_0^u\bigl(f^{(m)}(v)-a\bigr)\,dv\\
 &=f^{(m-1)}(u)-f^{(m-1)}(0)-au.
\end{align*}
Hence, with $P:=f-r$,
\[
 P^{(m-1)}(u)=f^{(m-1)}(0)+au,
\]
so repeated integration shows that $P$ is a polynomial of degree at most
$m$. Since $r=f-P$, the function $r$ is twice differentiable. If $m=2$,
then $r''=f''-a$ pointwise and $\|r''\|_\infty\le\lambda$. If $m\ge3$,
differentiating~\eqref{eq:supp-remainder-def} twice gives
\[
 r''(u)=\frac{1}{(m-3)!}\int_0^u
 (u-v)^{m-3}\bigl(f^{(m)}(v)-a\bigr)\,dv,
\]
which also yields the second inequality in~\eqref{eq:supp-remainder-bounds}.

Choose the sampled times
\begin{equation*}
 z_j:=\frac1T\left(1+\left\lfloor\frac{j(T-1)}{m}\right\rfloor\right),
 \qquad j=0,\ldots,m.
\end{equation*}
For $0\le j<k\le m$, using $k-j\ge1$ and
$\lfloor y\rfloor-\lfloor y'\rfloor\ge y-y'-1$, we obtain
\begin{align*}
 z_k-z_j
 &\ge\frac{(k-j)(T-1)/m-1}{T}\\
 &\ge(k-j)\frac{T-1-m}{mT}
 \ge\frac{k-j}{2m+1},
\end{align*}
where the last inequality uses $T\ge2m+1$. Thus the nodes are distinct and
uniformly separated, with a separation constant depending only on $m$.

Because the witness agrees with sampled gaps,
$0\le f(z_j)=\gap_{Tz_j}(x)\le1$. By
\eqref{eq:supp-remainder-bounds},
\begin{equation}
 |P(z_j)|\le1+C_m\lambda,
 \qquad j=0,\ldots,m.
 \label{eq:supp-node-values}
\end{equation}
Let $L_j$ be the Lagrange basis polynomial for the nodes
$z_0,\ldots,z_m$:
\[
 L_j(u):=\prod_{k\ne j}\frac{u-z_k}{z_j-z_k}.
\]
Since $|u-z_k|\le1$ for $u,z_k\in[0,1]$ and
$|z_j-z_k|\ge c_m|j-k|$ with $c_m=(2m+1)^{-1}$,
\begin{equation*}
 \|L_j''\|_\infty
 \le\frac{m(m-1)}{c_m^m j!(m-j)!}.
\end{equation*}
Indeed, the second derivative of the numerator is a sum of at most
$m(m-1)$ products, each containing $m-2$ factors of magnitude at most one.
The interpolation identity $P=\sum_{j=0}^mP(z_j)L_j$ and
\eqref{eq:supp-node-values} therefore imply
\begin{align*}
 \|P''\|_\infty
 &\le \max_j|P(z_j)|\sum_{j=0}^m\|L_j''\|_\infty\\
 &\le C_m(1+\lambda).
\end{align*}
Combining this with~\eqref{eq:supp-remainder-bounds} gives
$\|f''\|_\infty\le C_m(1+\lambda)$. The constant is independent of the
action $x$, and $m$ depends only on the fixed value of $\beta$, proving
\eqref{eq:supp-curvature}.
\end{proof}

\subsection{Higher-order MDBE upper bound}

\begin{theorem}[Higher-order MDBE upper bound; Theorem~\ref{thm:upper-higher-order} restated]
\label{thm:supp-upper-higher}
For every fixed $\beta>2$, there is $C_\beta>0$ such that every
$\nu\in\cH_T(\beta,\lambda)$ with $T\ge2\lceil\beta\rceil-1$ satisfies
\begin{equation*}
 \E_\nu[\Reg_T(\mathrm{MDBE})]
 \le C_\beta\min\Bigl\{T,\;T^{2/3}(\log T)^2
 +T^{5/7}(1+\lambda)^{1/7}(\log T)^{13/7}\Bigr\}.
\end{equation*}
In particular, for fixed $\beta$ and $\lambda$,
$\E[\Reg_T(\mathrm{MDBE})]=\widetilde O_\beta(T^{5/7})$.
\end{theorem}

\begin{proof}
Fix a witness family $(f_x)_{x\in[0,1]}$ of $\nu$ and let
$M_2:=\sup_x\|f_x''\|_\infty$ be its uniform curvature (Section~\ref{sec:smoothness-adaptive-bounds}), which is finite by
Lemma~\ref{lem:supp-curvature}. Consider a completed phase
$I_i=[\tau_{i-1},\tau_i)$ of length $h=\tau_i-\tau_{i-1}$. As in the proof
of Lemma~\ref{lem:supp-phase-below-two}, we may assume $h\ge3$, set
$t_0=\tau_{i-1}+1$, and choose an action $x_0$ optimal at $t_0$.
Lemma~\ref{lem:supp-quadratic-contact} gives, for every
$t\in[\tau_{i-1},\tau_i]$,
\[
 \gap_t(x_0)\le M_2(h/T)^2.
\]
If $M_2=0$, this gap is identically zero and no phase can be completed.
Suppose $M_2>0$. Since $x_0$ must be unsafe on some interval of span
$\ell\le h$,
\[
 (\log T)\ell^{2/3}
 \le2M_2(h/T)^2\ell.
\]
Thus
\[
 h^{7/3}\ge\frac{T^2\log T}{2M_2},
 \qquad
 h\ge h_2:=\left(\frac{T^2\log T}{2M_2}\right)^{3/7}.
\]
It follows that $\widetilde L\le1+T/h_2$. Applying
\eqref{eq:supp-nguyen-phase} and concavity as before,
\begin{align*}
 \E[\Reg_T(\mathrm{MDBE})]
 &\le C(\log T)^2
 \left(T^{2/3}+T h_2^{-1/3}\right)\\
 &\le C T^{2/3}(\log T)^2
 +2^{1/7}C\, T^{5/7}M_2^{1/7}(\log T)^{13/7}.
\end{align*}
Lemma~\ref{lem:supp-curvature} gives
$M_2^{1/7}\le C_\beta(1+\lambda)^{1/7}$. The deterministic cap
$\Reg_T\le T$ completes the proof.
\end{proof}

\section{Proof of the Minimax Lower Bound}
\label{app:lower-proof}

We first prove a one-block
information-theoretic lemma (Lemma~\ref{lem:supp-hidden-tent}) and bound
the H\"older coefficient of a glued polynomial bump
(Lemma~\ref{lem:supp-bump-holder}). We then analyze a stationary and a
time-varying construction
(Propositions~\ref{prop:supp-stationary-lower}
and~\ref{prop:supp-temporal-lower}).
Theorem~\ref{thm:supp-explicit-lower} combines them into a lower bound that
can be evaluated for every $T$, $\beta$, and $\lambda$;
Figure~\ref{fig:moving-peak}(b) plots it. Corollary~\ref{thm:supp-minimax-lower} derives
Theorem~\ref{thm:minimax-lower} from it, with $T_\beta=64$.

\subsection{A hidden tent over one block}

Fix $\varepsilon\in(0,1/4]$ and an integer $N$ with $1\le N\le(4\varepsilon)^{-1}$.
Place the centers $x_j=(4j-2)\varepsilon$, $j=1,\ldots,N$, and define
\begin{equation}
 g_j(x):=\left(1-\frac{|x-x_j|}{2\varepsilon}\right)_+.
 \label{eq:supp-spatial-tent}
\end{equation}
The supports $[(4j-4)\varepsilon,4j\varepsilon]\subseteq[0,1]$ meet only at their
endpoints, where the tents vanish, and $0\le g_j\le1$. Hence, for every
$x\in[0,1]$,
\begin{equation}
 \sum_{j=1}^N g_j(x)^2\le\sum_{j=1}^N g_j(x)\le1.
 \label{eq:supp-tent-sums}
\end{equation}

\begin{lemma}[A hidden tent over one block]
\label{lem:supp-hidden-tent}
Consider a block of $h$ rounds with a deterministic envelope
$q_1,\ldots,q_h\in[0,\bar q]$, where $\bar q<1/2$, and let
\[
 Q:=\sum_{t=1}^h q_t,
 \qquad
 S:=\sum_{t=1}^h q_t^2,
 \qquad
 \xi:=\frac{1}{1-4\bar q^2}.
\]
Let the hidden index $J$ be uniform on $[N]$, and let the rewards be
Bernoulli with means $\mu_t^{(J)}(x)=1/2+q_tg_J(x)$. Then every policy has
Bayes regret over the block at least
\begin{equation}
 Q\left(1-\frac1N-\sqrt{\frac{\xi S}{N}}\right).
 \label{eq:supp-one-block}
\end{equation}
The same bound holds conditionally on an arbitrary history before the
block when $J$ is drawn independently of that history.
\end{lemma}

\begin{proof}
Let $\mathbb P_j$ be the law of the block's history (actions, rewards, and
the policy's internal randomness) under index $j$, and let $\mathbb P_0$ be
the null law under which every reward is Bernoulli with mean $1/2$; write
$\E_j$ and $\E_0$ for the corresponding expectations. Under
index $j$, the best mean in round $t$ is $1/2+q_t$, attained at $x_j$, so
action $x$ has gap $q_t(1-g_j(x))$. The regret over the block is therefore
$Q-G_j$, where
\[
 G_j:=\sum_{t=1}^h q_tg_j(X_t)\in[0,Q].
\]
Because $G_j$ takes values in $[0,Q]$,
$\E_j[G_j]\le\E_0[G_j]+Q\TV(\mathbb P_j,\mathbb P_0)$, and
by~\eqref{eq:supp-tent-sums},
\[
 \frac1N\sum_{j=1}^N\E_0[G_j]
 =\frac1N\E_0\!\left[\sum_{t=1}^h q_t\sum_{j=1}^N g_j(X_t)\right]
 \le\frac QN.
\]
Writing $\operatorname{kl}$ for the Kullback--Leibler divergence between two
Bernoulli distributions, indexed by their means, the chain rule for
relative entropy gives
\begin{equation*}
 \KL(\mathbb P_0,\mathbb P_j)
 =\sum_{t=1}^h\E_0\!\left[
 \operatorname{kl}\!\left(\tfrac12,
 \tfrac12+q_tg_j(X_t)\right)\right].
\end{equation*}
For $|z|<1/2$,
$\operatorname{kl}(\tfrac12,\tfrac12+z)=-\tfrac12\log(1-4z^2)
\le2z^2/(1-4z^2)$, because $-\log(1-w)\le w/(1-w)$ for $w\in[0,1)$. For
$|z|\le\bar q$, this is at most $2\xi z^2$.
Then~\eqref{eq:supp-tent-sums} gives
\begin{align}
 \frac1N\sum_{j=1}^N\KL(\mathbb P_0,\mathbb P_j)
 &\le\frac{2\xi}{N}\sum_{t=1}^h q_t^2\,
 \E_0\!\left[\sum_{j=1}^N g_j(X_t)^2\right]
 \nonumber\\
 &\le\frac{2\xi S}{N}.
 \label{eq:supp-average-kl}
\end{align}
By Pinsker's inequality, Jensen's inequality,
and~\eqref{eq:supp-average-kl},
\[
 \frac1N\sum_{j=1}^N\TV(\mathbb P_j,\mathbb P_0)
 \le\sqrt{\frac1{2N}\sum_{j=1}^N\KL(\mathbb P_0,\mathbb P_j)}
 \le\sqrt{\frac{\xi S}{N}}.
\]
Averaging the regret $Q-\E_j[G_j]$ over $j$ and combining the three
displays proves~\eqref{eq:supp-one-block}. For the conditional statement,
condition on the history before the block. The policy's conditional
kernels are then fixed, while $J$ is still uniform and independent of that
history, so the same argument applies verbatim; taking expectations over
the history completes the proof.
\end{proof}

\paragraph{Proof of Lemma~\ref{lem:hidden-tent-block}.}
Let $\varepsilon\le1/16$ and $N=\lfloor(4\varepsilon)^{-1}\rfloor$, so that
$1/N<4\varepsilon/(1-4\varepsilon)\le\frac{16}3\varepsilon\le\frac13$. If
$q_t\le c_1\varepsilon\le1/4$ throughout the block and $q_t\ge c_2\varepsilon$ on at
least $c_3h$ rounds, then $\xi\le4/3$, $Q\ge c_2c_3h\varepsilon$, and
$S\le c_1^2\varepsilon^2h$, so that $\sqrt{\xi S/N}\le\frac83c_1\sqrt{h\varepsilon^3}$.
Whenever $h\varepsilon^3\le c_4:=1/(256c_1^2)$, the bracket
in~\eqref{eq:supp-one-block} is therefore at least
$1-\frac13-\frac16=\frac12$, and every policy has Bayes regret at least
$c_5h\varepsilon$ with $c_5:=c_2c_3/2$.

\subsection{A polynomial temporal bump and its H\"older norm}

For $\beta>0$, let $k:=\lceil\beta\rceil$, so that $m=k-1$ is the integer
of Definition~\ref{def:holder} and $\beta-m\in(0,1]$. Define the bump
\begin{equation*}
 \varphi_k(y):=
 \begin{cases}
 \bigl(4y(1-y)\bigr)^k, & 0\le y\le1,\\
 0, & \text{otherwise},
 \end{cases}
\end{equation*}
and the constant
\begin{equation*}
 L_\beta:=4^k\,k!.
\end{equation*}
Then $0\le\varphi_k\le1$ and $\varphi_k(1/2)=1$. Because $y^k(1-y)^k$ has
zeros of order $k$ at $0$ and $1$, all derivatives of $\varphi_k$ of order
less than $k$ vanish there, so $\varphi_k\in C^m(\R)$. With $z=2y-1$, we
have $\varphi_k=(1-z^2)^k$, and Rodrigues' formula gives
$\varphi_k^{(k)}(y)=(-4)^kk!\,P_k(2y-1)$ on $(0,1)$, where $P_k$ is the
Legendre polynomial of degree $k$. Since $|P_k|\le1$ on $[-1,1]$, with
equality at $\pm1$,
\begin{equation}
 \sup_{0<y<1}\bigl|\varphi_k^{(k)}(y)\bigr|=L_\beta.
 \label{eq:supp-bump-top-derivative}
\end{equation}

\begin{lemma}[Glued polynomial bump]
\label{lem:supp-bump-holder}
Let $T,h\ge1$ be integers, $H\ge0$, and $\omega_1,\omega_2,\ldots\in[0,1]$.
The function
\begin{equation*}
 F(u):=H\sum_{b\ge1}\omega_b\,
 \varphi_k\!\left(\frac{Tu-(b-1)h-1/2}{h}\right)
\end{equation*}
belongs to $C^m(\R)$ and satisfies, for all $u,v\in\R$,
\begin{equation}
 \bigl|F^{(m)}(u)-F^{(m)}(v)\bigr|
 \le L_\beta H\left(\frac{T}{h}\right)^{\beta}|u-v|^{\beta-m}.
 \label{eq:supp-bump-holder-bound}
\end{equation}
\end{lemma}

\begin{proof}
Let $\psi:=\varphi_k^{(m)}$ and
$\Psi(y):=\sum_{b\ge1}\omega_b\psi(y-b+1)$, so that
$F^{(m)}(u)=H(T/h)^m\Psi((Tu-1/2)/h)$. The $b$-th copy of $\psi$ is
supported on $[b-1,b]$, and $\psi$ vanishes at $0$ and $1$. Hence $\Psi$
is continuous and, away from the integers, differentiable with
$|\Psi'|\le\sup|\varphi_k^{(k)}|=L_\beta$
by~\eqref{eq:supp-bump-top-derivative}, so $\Psi$ is $L_\beta$-Lipschitz on
$\R$. Moreover, $|\psi(y)|\le L_\beta\min\{y,1-y\}\le L_\beta/2$ on
$[0,1]$, so $|\Psi|\le L_\beta/2$. Therefore, for all $y,z\in\R$,
\[
 |\Psi(y)-\Psi(z)|
 \le\min\{L_\beta|y-z|,\,L_\beta\}
 \le L_\beta|y-z|^{\beta-m},
\]
and the substitution $y=(Tu-1/2)/h$, $z=(Tv-1/2)/h$
gives~\eqref{eq:supp-bump-holder-bound}.
\end{proof}

\subsection{Stationary and time-varying components}

Throughout this subsection, $N\ge2$ is an integer and $\varepsilon:=1/(4N)$, so
that the $N$ tents~\eqref{eq:supp-spatial-tent} have radius $1/(2N)$ and
slope $2N$, and we write
\[
 \xi_N:=\frac{N^2}{N^2-1},
 \qquad
 \rho:=\frac78-\sqrt{\frac2{63}}\approx0.6968.
\]
An envelope bounded by $\bar q=1/(2N)$ keeps every reward function
$1/2+q_tg_j$ $1$-Lipschitz with values in $[1/2,3/4]$, and gives
$\xi=\xi_N$ in Lemma~\ref{lem:supp-hidden-tent}.

\begin{proposition}[Stationary component]
\label{prop:supp-stationary-lower}
For every $T\ge1$, $\beta>0$, $\lambda\ge0$, and integer $N\ge2$,
\begin{equation}
 \inf_\pi\sup_{\nu\in\cH_T(\beta,\lambda)}
 \E_\nu[\Reg_T(\pi)]
 \ge\frac{T}{2N}\left(1-\frac1N-\sqrt{\frac{\xi_NT}{4N^3}}\right).
 \label{eq:supp-stationary-lower}
\end{equation}
In particular, if $T\ge64$ and $N=\lceil2T^{1/3}\rceil$, the right-hand side
is at least $c_{\mathrm{st}}T^{2/3}$ with
$c_{\mathrm{st}}:=2\rho/9\approx0.1549$.
\end{proposition}

\begin{proof}
Use one hidden tent for all $T$ rounds, with constant envelope
$q_t=1/(2N)$. Then $Q=T/(2N)$ and $S=T/(4N^2)$, and
Lemma~\ref{lem:supp-hidden-tent} gives~\eqref{eq:supp-stationary-lower} as
a lower bound on the Bayes regret. For every fixed action, the gap is
constant in time, so a constant witness with H\"older coefficient zero exists,
and the environment belongs to $\cH_T(\beta,\lambda)$ for every $\beta>0$
and $\lambda\ge0$. The Bayes regret is an average over the $N$ indices, so,
for every policy, some index realizes at least the same regret. For the
particular choice of $N$, $T\ge64$ gives $N\ge2T^{1/3}\ge8$ and
$N\le2T^{1/3}+1\le\frac94T^{1/3}$. Hence $1/N\le1/8$, $\xi_N\le64/63$,
and $\xi_NT/(4N^3)\le2/63$, so the bracket is at least $\rho$, and
$T/(2N)\ge\frac29T^{2/3}$.
\end{proof}

For an integer $h\ge1$ and $r\in\{1,2\}$, let
\[
 \bar\varphi_r(h):=\frac1h\sum_{i=1}^h\varphi_k\!\left(\frac{i-1/2}{h}\right)^{\!r}
\]
denote the midpoint averages of $\varphi_k$ and $\varphi_k^2$.

\begin{proposition}[Time-varying component]
\label{prop:supp-temporal-lower}
Let $T\ge1$, $\beta>0$, $\lambda\ge0$, and let $N\ge2$ and $h\in[T]$ be
integers. Set
\begin{equation}
 H:=\min\left\{\frac1{2N},\;\frac{\lambda h^\beta}{L_\beta T^\beta}\right\}.
 \label{eq:supp-height-choice}
\end{equation}
Then
\begin{equation}
 \inf_\pi\sup_{\nu\in\cH_T(\beta,\lambda)}
 \E_\nu[\Reg_T(\pi)]
 \ge\Bigl\lfloor\frac Th\Bigr\rfloor Hh\,\bar\varphi_1(h)
 \left(1-\frac1N-H\sqrt{\frac{\xi_Nh\,\bar\varphi_2(h)}{N}}\right).
 \label{eq:supp-temporal-lower}
\end{equation}
\end{proposition}

\begin{proof}
Let $b_{\max}:=\lfloor T/h\rfloor$. Before the
interaction begins, draw $J_1,\ldots,J_{b_{\max}}$ independently and uniformly from
$[N]$; this is a prior over oblivious environments. On the rounds
$t=(b-1)h+1,\ldots,bh$ of block $b\in[b_{\max}]$, set
\begin{equation*}
 \mu_t(x)=\frac12+q_tg_{J_b}(x),
 \qquad
 q_t:=H\varphi_k\!\left(\frac{t-(b-1)h-1/2}{h}\right),
\end{equation*}
and set $\mu_t(x)=1/2$ on the $T-b_{\max}h$ leftover rounds. Rewards are
conditionally independent Bernoulli variables with these means. Since
$q_t\le H\le1/(2N)$, every $\mu_t$ is $1$-Lipschitz with values in
$[1/2,3/4]$.

For each fixed action $x$, define the witness
\[
 f_x(u):=H\sum_{b=1}^{b_{\max}}\bigl(1-g_{J_b}(x)\bigr)
 \varphi_k\!\left(\frac{Tu-(b-1)h-1/2}{h}\right).
\]
For a round $t$ of block $b$, only the $b$-th term is nonzero at $u=t/T$,
and it equals $(1-g_{J_b}(x))q_t=\gap_t(x)$; on the leftover rounds, every
term and every gap vanish. Lemma~\ref{lem:supp-bump-holder}, applied with
$\omega_b=1-g_{J_b}(x)\in[0,1]$, and~\eqref{eq:supp-height-choice} show
that $f_x\in C^m([0,1])$ and
\[
 \bigl|f_x^{(m)}(u)-f_x^{(m)}(v)\bigr|
 \le L_\beta H(T/h)^\beta|u-v|^{\beta-m}
 \le\lambda|u-v|^{\beta-m}.
\]
Thus every realization of the construction lies in $\cH_T(\beta,\lambda)$.

In block $b$, the envelope has $\bar q=H\le1/(2N)$, $Q=Hh\,\bar\varphi_1(h)$, and
$S=H^2h\,\bar\varphi_2(h)$. Because $J_b$ is independent of the history before the
block, the conditional form of Lemma~\ref{lem:supp-hidden-tent} bounds the
expected regret of each block by $Hh\,\bar\varphi_1(h)$ times the bracket
in~\eqref{eq:supp-temporal-lower}. Summing over the $b_{\max}$ blocks bounds the
Bayes regret. As in Proposition~\ref{prop:supp-stationary-lower}, the Bayes
regret averages over finitely many index sequences $(J_1,\ldots,J_{b_{\max}})$, so,
for every policy, one realization has at least this regret.
\end{proof}

\subsection{The lower bound and its rate form}

\begin{theorem}[Minimax lower bound]
\label{thm:supp-explicit-lower}
For every $T\ge1$, $\beta>0$, and $\lambda\ge0$, the minimax regret
$\inf_\pi\sup_{\nu\in\cH_T(\beta,\lambda)}\E_\nu[\Reg_T(\pi)]$ is at least
the larger of two quantities: the maximum of the right-hand side
of~\eqref{eq:supp-stationary-lower} over integers $N\ge2$, and the maximum
of the right-hand side of~\eqref{eq:supp-temporal-lower} over integers
$N\ge2$ and $h\in[T]$.
\end{theorem}

\begin{proof}
For every choice of the free parameters,
Propositions~\ref{prop:supp-stationary-lower}
and~\ref{prop:supp-temporal-lower} bound the same minimax quantity from
below.
\end{proof}

Figure~\ref{fig:moving-peak}(b) evaluates this bound numerically; any choice
of $N$ and $h$ gives a valid bound, so an inexact maximization can only
lower the plotted curve (Section~\ref{app:reproducibility}). For the rate
form, let $k=\lceil\beta\rceil$ and
\[
 \Phi_k:=\int_0^1\varphi_k=\frac{4^k(k!)^2}{(2k+1)!},
 \qquad
 \Phi_k^-:=\Phi_k-\frac{k(2k-1)}{12288}.
\]
Since $\varphi_k=w^k$ with $w=4y(1-y)$, $|w|\le1$, $|w'|\le4$, and
$w''=-8$, we have $|\varphi_k''|\le16k(k-1)+8k=8k(2k-1)$ on $[0,1]$. The
error bound of the midpoint rule then gives, for $h\ge64$,
\begin{equation}
 \bar\varphi_1(h)\ge \Phi_k-\frac{8k(2k-1)}{24h^2}\ge \Phi_k^-,
 \qquad
 \bar\varphi_2(h)\le1.
 \label{eq:supp-midpoint}
\end{equation}

\begin{corollary}[Minimax dynamic-regret lower bound; Theorem~\ref{thm:minimax-lower} restated]
\label{thm:supp-minimax-lower}
For $\beta>0$, define
\begin{align*}
 c_{\mathrm{int}}&:=\frac{\rho}{9}\Bigl(\frac{64}{65}\Bigr)^{1/3}
 \Phi_k^-\Bigl(\frac{4}{L_\beta}\Bigr)^{\frac1{3\beta+1}},
 \qquad
 c_{\mathrm{lin}}:=\frac{\rho\,\Phi_k^-}{32},\\
 c_\beta&:=\min\Biggl\{
 \frac{c_{\mathrm{st}}}{1+(L_\beta/4)^{\frac1{3\beta+1}}},\;
 \frac{\min\{c_{\mathrm{st}},c_{\mathrm{int}}\}}2,\;
 c_{\mathrm{lin}}\Biggr\}.
\end{align*}
Then, for every $T\ge T_\beta:=64$ and $\lambda\ge0$,
\begin{equation*}
 \inf_\pi\sup_{\nu\in\cH_T(\beta,\lambda)}
 \E_\nu[\Reg_T(\pi)]
 \ge c_\beta\min\Bigl\{T,\;T^{2/3}
 +T^{\frac{2\beta+1}{3\beta+1}}
 \lambda^{\frac{1}{3\beta+1}}\Bigr\}.
\end{equation*}
Numerically, $c_\beta\approx0.0145$ for $0<\beta\le1$,
$c_\beta\approx0.0116$ for $1<\beta\le2$, and $c_\beta\approx0.0099$ at
$\beta=3$.
\end{corollary}

\begin{proof}
Write $U:=T^{2/3}$ and
$V:=T^{\frac{2\beta+1}{3\beta+1}}\lambda^{\frac1{3\beta+1}}$, and let $R$
denote the minimax regret. By
Proposition~\ref{prop:supp-stationary-lower}, $R\ge c_{\mathrm{st}}U$ for
every $\lambda$. Let
\[
 h_*:=\left(\frac{L_\beta T^\beta}{4\lambda}\right)^{\frac3{3\beta+1}}
\]
(with $h_*=\infty$ if $\lambda=0$). An integer $h$ satisfies $h\ge h_*$ if
and only if $1/(4h^{1/3})\le\lambda h^\beta/(L_\beta T^\beta)$. We
distinguish three cases.

\emph{Case $h_*>T$.} Then $\lambda<L_\beta T^{-1/3}/4$, so
$V<(L_\beta/4)^{\frac1{3\beta+1}}U$, and
\[
 R\ge c_{\mathrm{st}}U
 \ge\frac{c_{\mathrm{st}}(U+V)}{1+(L_\beta/4)^{\frac1{3\beta+1}}}.
\]

\emph{Case $64\le h_*\le T$.} Take $h:=\lceil h_*\rceil\in[64,T]$, so that
$h\le\frac{65}{64}h_*$, and $N:=\lceil2h^{1/3}\rceil$, so that
$8\le N\le\frac94h^{1/3}$. Then
$1/(2N)\le1/(4h^{1/3})\le\lambda h^\beta/(L_\beta T^\beta)$, so $H=1/(2N)$
in~\eqref{eq:supp-height-choice}. As in the proof of
Proposition~\ref{prop:supp-stationary-lower}, $1/N\le1/8$ and, using
$\bar\varphi_2(h)\le1$,
\[
 H\sqrt{\xi_Nh\,\bar\varphi_2(h)/N}\le\frac{\sqrt{\xi_Nh}}{2N^{3/2}}
 \le\sqrt{\frac{2}{63}},
\]
so the bracket in~\eqref{eq:supp-temporal-lower} is at least $\rho$. Using
$\lfloor T/h\rfloor\ge T/(2h)$ and~\eqref{eq:supp-midpoint},
\begin{align*}
 R&\ge\frac{T}{2h}\cdot\frac{h\,\Phi_k^-}{2N}\,\rho
 \ge\frac{\rho\,\Phi_k^-\,T}{9h^{1/3}}\\
 &\ge\frac{\rho}{9}\Bigl(\frac{64}{65}\Bigr)^{1/3}\Phi_k^-\,T h_*^{-1/3}
 =c_{\mathrm{int}}V.
\end{align*}
Hence $R\ge\max\{c_{\mathrm{st}}U,c_{\mathrm{int}}V\}
\ge\frac12\min\{c_{\mathrm{st}},c_{\mathrm{int}}\}(U+V)$.

\emph{Case $h_*<64$.} Take $h=64$ and $N=8$. Then $H=1/16$, the bracket is
again at least $\rho$, each block has $Q=4\bar\varphi_1(64)\ge4\Phi_k^-$, and
$\lfloor T/64\rfloor\ge T/128$, so $R\ge(T/128)\cdot4\Phi_k^-\rho
=c_{\mathrm{lin}}T$.

In every case, $R\ge c_\beta\min\{T,U+V\}$.
\end{proof}

\section{Experimental Details and Reproducibility}
\label{app:reproducibility}

\subsection{Scope, code, and commands}

The experiment uses no external, proprietary, or human-subject dataset.
Every reward sequence is generated by the included code, so no data
download, cleaning, or preprocessing step is required. The code consists of
two programs. The program \texttt{run\_experiment.py} tunes the constant
$c_0$ of MDBE (Section~\ref{app:repro-tuning}), runs MDBE, BinningUCB, and
uniform play on the moving peak (Section~\ref{app:repro-protocol}), and
writes Figure~\ref{fig:moving-peak} together with every number reported in
Section~\ref{sec:experiment} and in this section. The program
\texttt{verify\_optimized\_mdbe\_code.py} checks the implementation of MDBE
(Section~\ref{app:repro-policies}). The code is available at
\url{https://github.com/magnetar-iiith/MAB/tree/main/NonStationaryBandits/HolderSmoothness}.
The reported results were produced by
\begin{verbatim}
python run_experiment.py --horizon 10000000 --seed 42 --trials 10 --tune 0.1
\end{verbatim}
and the README of the code lists every command. Each run draws four random
streams (reward noise, environment, policy, and replay schedule) from the
xoshiro256** generator. Their seeds are derived by a NumPy
\texttt{SeedSequence} from the base seed~$42$, the purpose of the run
(tuning or experiment), the horizon, and the index of the run. Repeating the
command therefore reproduces every run exactly, whatever the number of
processes used.

\subsection{Environment}

The evaluation environment is the moving peak of the Example in
Section~\ref{sec:setting} with $A=1/2$ and $x^\star(u)=\tfrac12+0.4\sin(2\pi u)$:
\[
 \mu_t(x)=1-A\bigl(x-x^\star(t/T)\bigr)^2,
 \qquad Y_t\sim\Ber\bigl(\mu_t(X_t)\bigr),
 \qquad t\in[T].
\]
Since $x^\star(u)\in[0.1,0.9]$, the optimal reward is $\mu_t^\star=1$, and
the code accumulates the exact instantaneous gap
$\gap_t(X_t)=A(X_t-x^\star(t/T))^2$, so reported regrets are exact
pseudo-regrets rather than estimates from realized rewards. The expected
regret of uniform play is
$\sum_{t=1}^T\frac A3\{x^\star(t/T)^3+(1-x^\star(t/T))^3\}\ge AT/12$, which
is linear in $T$; Table~\ref{tab:repro-results} reports regret relative to
this quantity. As shown in the Example, the environment belongs to
$\cH_T(\beta,\lambda)$ for every $\beta>0$; Section~\ref{app:repro-bounds}
computes the smallest admissible $\lambda$ for $\beta=2$.

\subsection{Policies}
\label{app:repro-policies}

\paragraph{MDBE.}
The implementation follows Appendix~\ref{app:mdbe}. Replays at depth $0$
are not drawn: $\cT_0$ has a single bin, so such a replay can neither evict
a bin nor change the sampling probabilities. The implementation uses two
shortcuts that provably leave every decision unchanged. First, estimates
are nonnegative and the threshold in~\eqref{eq:supp-eviction} is
nondecreasing in $s_2-s_1$, so a pair $(B',B)$ that does not
violate~\eqref{eq:supp-eviction} at round $t-1$ can violate it at round $t$
only if $B'$ contains $X_t$ and $Y_t>0$, or, when $c_0\log T<1$, if $B'$
contained $X_{t-1}$; only these challengers are tested. Second, for a fixed
pair, per-bin prefix sums stored every $32$ rounds bound the window sums
over a whole range of start times $s_1$, and only ranges whose bound does
not exclude a violation are scanned exactly. The program
\texttt{verify\_optimized\_mdbe\_code.py} runs this implementation and a
literal implementation of
Algorithms~\ref{alg:supp-mdbe}--\ref{alg:supp-eviction}, written from the
pseudocode of \citet{Nguyen2025} without either shortcut, on the moving peak
with the same random numbers. It compares the action of every round, the
regret, the restart rounds, and the numbers of evictions, replays, and
blocks. For seed~$42$ and $T=2\times10^4$, with two runs on the moving peak
and two on stationary tuning peaks for each
$c_0\in\{0.3,0.6,0.65,0.7\}$ (between $0$ and $54$ restarts and between $4$
and $831$ evictions per run), every output agrees. We did not use the implementation released by
\citet{Nguyen2025} because it differs slightly from the published
pseudocode.

\paragraph{BinningUCB.}
For horizon $T$, BinningUCB partitions $[0,1]$ into
$\lfloor(T/\log T)^{1/3}\rfloor$ equal bins, pulls each bin once, and then
plays the midpoint of the bin $B$ maximizing
$\bar Y_B+c_{\mathrm{UCB}}\sqrt{\log T/(n_B+10^{-9})}$, where $\bar Y_B$ and
$n_B$ are the empirical mean reward and the number of pulls of $B$ (ties to
the lowest index), with $c_{\mathrm{UCB}}=1$, the default in the code of \citet{Nguyen2025}. It never
restarts. This is the baseline of \citet{Nguyen2025}.

\paragraph{Uniform play.}
$X_t\sim\Unif([0,1])$ independently of the past.

\subsection{Tuning of \texorpdfstring{$c_0$}{c\textunderscore 0}}
\label{app:repro-tuning}

With the constant of the analysis, $c_0=3+7(e-1)\sqrt2\approx20.01$, the
threshold~\eqref{eq:supp-eviction} is so large that MDBE does not leave
uniform play at our horizons: in 10 full runs at $T=10^{7}$ on the stationary peaks described next, no run restarted, no bin was evicted, and the regret was on average $1.0000$ times the expected regret of uniform play. We therefore tune $c_0$ on
stationary peaks, which are not the evaluation environment:
$\mu(x)=1-A(x-x_0)^2$ with $A=1/2$, where the location $x_0$ is drawn from
$\Unif([0.1,0.9])$ independently for each run, so that the tuned constant
cannot exploit the position of the peak relative to the dyadic grid. In a
stationary environment, every restart is a false alarm. For each $c_0$ on
the grid $\{0.10,0.15,0.20,\ldots,2.00\}$ of step $0.05$, in increasing
order, we run MDBE 10 times at $T=10^{7}$ and estimate the false-restart
probability by the fraction of runs with at least one restart. We select
the first, that is, the smallest, $c_0$ whose estimate is below $0.1$; with
10 runs, this is the smallest $c_0$ for which no run restarts. Since only
whether a run restarts matters, a tuning run stops at its first restart,
and the runs of a value stop as soon as one of them has restarted; for a
failing value, we therefore record only that at least one run restarted.
Table~\ref{tab:repro-tuning} shows that this selects $c_0=0.65$.
BinningUCB keeps its default constant, so that only MDBE is tuned.

\begin{table}[t]
\centering
\caption{Tuning of $c_0$ on stationary peaks at $T=10^{7}$ (10 runs per
value; peak location drawn uniformly from $[0.1,0.9]$ in each run), in the
order evaluated. A failing value is stopped at its first restart, so only
``at least one'' is recorded. Bold: selected value. The last row is the
constant of the analysis, run for the full horizon as a reference.}
\label{tab:repro-tuning}
\begin{tabular}{@{}rcc@{}}
\toprule
$c_0$ & Runs with a restart & Estimated false-restart probability\\
\midrule
$0.10,0.15,\ldots,0.60$ (11 values) & $\ge1$/10 each & $\ge0.1$\\
\textbf{0.65} & \textbf{0/10} & \textbf{0.0}\\
\midrule
$3+7(e-1)\sqrt2\approx20.01$ & 0/10 & 0.0\\
\bottomrule
\end{tabular}
\end{table}

\subsection{Protocol and results}
\label{app:repro-protocol}

For every horizon
$T\in\{10^{4},3\cdot10^{4},10^{5},3\cdot10^{5},10^{6},3\cdot10^{6},10^{7}\}$, we run
each policy 10 times. Runs with the same index face the same reward
noise (common random numbers), so comparisons are paired. Each run records
its cumulative regret at $200$ checkpoints and its final regret.
Table~\ref{tab:repro-results} reports the mean final regret with the
half-width of the $95\%$ confidence interval based on the $t$ distribution,
the mean ratio of the regret to the expected regret of uniform play, and
two-sided Wilcoxon signed-rank tests on the paired runs.
MDBE has lower regret than uniform play in 54 of the 70 paired runs, including all 10 at $T=10^{6}$ and at $T=10^{7}$ (Wilcoxon $p<0.05$ only for $T\ge10^{6}$), and BinningUCB has lower regret than MDBE in all 70 of them ($p=0.002$ at every horizon). Up to $T=10^{5}$, the mean regret of MDBE is within $2\%$ of the expected regret of uniform play. At $T=10^{7}$, it is $0.67$ times the expected regret of uniform play and $13$ times the mean regret of BinningUCB, and MDBE does not restart; across all horizons, a single run (at $T=10^{4}$) restarts once. Figure~\ref{fig:moving-peak}(a) shows the mean cumulative regret
at $T=10^{7}$, with one standard deviation across runs.

\begin{table}[t]
\centering
\caption{Final dynamic regret on the moving peak (mean $\pm$ half-width of
the $95\%$ confidence interval over 10 runs), its ratio to the
expected regret of uniform play, and two-sided Wilcoxon signed-rank
$p$-values for the paired comparisons of MDBE with uniform play and of
BinningUCB with MDBE ($0.002$ is the smallest value attainable with
10 pairs). MDBE uses the tuned constant $c_0=0.65$.}
\label{tab:repro-results}
\small
\begin{tabular}{@{}r rrr rrr rr@{}}
\toprule
& \multicolumn{3}{c}{MDBE} & \multicolumn{3}{c}{BinningUCB}
& \multicolumn{2}{c}{Uniform play}\\
\cmidrule(lr){2-4}\cmidrule(lr){5-7}\cmidrule(l){8-9}
$T$ & Regret & Ratio & $p$ & Regret & Ratio & $p$ & Regret & Ratio\\
\midrule
$10^{4}$ & $818\pm55$ & $1.002$ & $0.922$ & $296\pm11$ & $0.363$ & $0.002$ & $815\pm8$ & $0.998$\\
$3\cdot10^{4}$ & $2{,}448\pm348$ & $0.999$ & $1.000$ & $708\pm18$ & $0.289$ & $0.002$ & $2{,}453\pm7$ & $1.001$\\
$10^{5}$ & $8{,}066\pm350$ & $0.988$ & $0.846$ & $1{,}678\pm75$ & $0.205$ & $0.002$ & $8{,}168\pm15$ & $1.000$\\
$3\cdot10^{5}$ & $23{,}571\pm1{,}703$ & $0.962$ & $0.064$ & $3{,}647\pm70$ & $0.149$ & $0.002$ & $24{,}506\pm34$ & $1.000$\\
$10^{6}$ & $69{,}836\pm1{,}689$ & $0.855$ & $0.002$ & $8{,}599\pm159$ & $0.105$ & $0.002$ & $81{,}681\pm73$ & $1.000$\\
$3\cdot10^{6}$ & $222{,}177\pm12{,}964$ & $0.907$ & $0.014$ & $18{,}540\pm584$ & $0.076$ & $0.002$ & $245{,}029\pm88$ & $1.000$\\
$10^{7}$ & $549{,}480\pm22{,}859$ & $0.673$ & $0.002$ & $42{,}078\pm1{,}292$ & $0.052$ & $0.002$ & $816{,}779\pm179$ & $1.000$\\
\bottomrule
\end{tabular}
\end{table}

\subsection{The bounds in \texorpdfstring{Figure~\ref{fig:moving-peak}(b)}{Figure 1(b)}}
\label{app:repro-bounds}

\paragraph{Upper bound.}
The dash-dotted curve is MDBE's upper bound (Theorem~\ref{thm:upper-below-two}) for the class
$\cH_T(2,\lambda_2)$, which contains the instance; $\lambda_2$ is computed
below. For $0<\beta\le2$, the proof of
Theorem~\ref{thm:supp-upper-below-two} gives, before the cap at $T$,
\[
 \E[\Reg_T(\mathrm{MDBE})]
 \le C(\log T)^2\,T^{2/3}\Bigl(1+\frac{T}{h_{\beta,\lambda}}\Bigr)^{1/3},
 \qquad
 h_{\beta,\lambda}=
 \Bigl(\frac{T^\beta\log T}{2\theta_\beta\lambda}\Bigr)^{\frac{3}{3\beta+1}},
\]
where $h_{\beta,\lambda}$ is the minimum length of a completed significant
phase (Lemma~\ref{lem:supp-phase-below-two}), $\theta_\beta$ is the
constant of Lemma~\ref{lem:supp-contact-below-two} ($\theta_2=1$), and $C$
is the constant
of Theorem~\ref{thm:supp-nguyen-phase}. That theorem is Theorem~2 of
\citet{Nguyen2025}, whose constant is
$C=\bar c_1^{\mathrm N}:=12(c_A^{\mathrm N}+c_B^{\mathrm N})+2$ \citep[Table~2]{Nguyen2025}; the
superscript $\mathrm N$ marks their constants, which are unrelated to the
constants $c_1,\ldots,c_5$ of Lemma~\ref{lem:hidden-tent-block}. Here
$c_A^{\mathrm N}=18(c_0+c_1^{\mathrm N}+10)$,
$c_B^{\mathrm N}=c_3^{\mathrm N}c_4^{\mathrm N}+c_5^{\mathrm N}+1$,
$c_0=3+7(e-1)\sqrt2$, $c_1^{\mathrm N}=7(e-1)\sqrt2$,
$c_3^{\mathrm N}=140+4c_1^{\mathrm N}$, and $c_4^{\mathrm N}=192$; the
remaining $c_5^{\mathrm N}>0$ is an unspecified numerical constant (their
Eq.~(21)). Setting $c_5^{\mathrm N}=0$ gives
$C>489{,}495$. We plot the bound with this value of the explicit part,
$489{,}495.66$, so the plotted curve lies below the proven bound. It grows
from $3.7\times10^{10}$ at $T=10^{4}$ to $1.4\times10^{13}$ at $T=10^{7}$ and
thus exceeds $T$ at every plotted horizon: at these horizons, the theorem
describes how the regret scales, not its level.

\paragraph{Lower bound.}
The dotted curve is the minimax lower bound of
Theorem~\ref{thm:supp-explicit-lower}, from which Theorem~\ref{thm:minimax-lower} is
derived (Corollary~\ref{thm:supp-minimax-lower}), for $\beta=2$ and
$\lambda=\lambda_2$, where $\lambda_2$ is the smallest $\lambda$ for which
the witnesses $f_x(u)=A(x-x^\star(u))^2$ of the moving peak satisfy
Definition~\ref{def:holder} with $\beta=2$. For $\beta=2$, the definition
requires $f_x'$ to be $\lambda$-Lipschitz, so
$\lambda_2=\sup_{x,u}|f_x''(u)|$. With $x^\star(u)=\frac12+a\sin(2\pi u)$,
\[
 f_x''(u)=2A\bigl[x^{\star\prime}(u)^2-(x-x^\star(u))\,x^{\star\prime\prime}(u)\bigr],
\]
and $\sup_{x\in[0,1]}|x-x^\star(u)|=\frac12+a|\sin(2\pi u)|$, so
$\sup_x|f_x''(u)|\le8\pi^2Aa\bigl(a+\frac12|\sin(2\pi u)|\bigr)$, with
equality when $|\sin(2\pi u)|=1$ (at $x=0$ or $x=1$). The supremum over
$u$ is therefore attained at $|\sin(2\pi u)|=1$:
\[
 \lambda_2=8\pi^2Aa\Bigl(a+\frac12\Bigr)=1.44\pi^2\approx14.2
\]
for $A=1/2$ and $a=0.4$. The instance therefore belongs to
$\cH_T(2,\lambda_2)$. For each $T$, we maximize the bound of
Theorem~\ref{thm:supp-explicit-lower} over $N\ge2$ and $h\in[T]$ (all
$h\le64$, $240$ logarithmically spaced values of $h$, and a local
refinement, with up to $41$ values of $N$ for each $h$). The midpoint
averages $\bar\varphi_r(h)$ are summed exactly for $h\le10^6$. For larger $h$, they
are replaced by the integrals of $\varphi_k$ and $\varphi_k^2$, shifted by
the midpoint-rule error bound, $\sup|\varphi_k''|/(24h^2)$ or
$\sup|(\varphi_k^2)''|/(24h^2)$ respectively, in the conservative direction, as in~\eqref{eq:supp-midpoint}. The stationary construction attains the maximum for $T$ below about $2\times10^{4}$ (in particular at $T=10^{4}$) and the time-varying construction above. At $T=10^{7}$, the bound is $17{,}443\approx0.38\,T^{2/3}$, attained with $N=94$ tents and blocks of $h\approx1.1\times10^{6}$ rounds. The closed form of Corollary~\ref{thm:supp-minimax-lower}, with $c_\beta\approx0.0116$ at $\beta=2$, is about $8$ times smaller there. The bound concerns
the worst case over $\cH_T(2,\lambda_2)$, not this instance: a policy that
plays $x^\star(t/T)$ in every round has zero regret on the instance, yet
it, like every other policy, suffers at least the plotted regret on some
environment of the class.

\subsection{Software and hardware used}

The experiment is CPU-based and does not use GPU acceleration. Details are
provided in Table~\ref{tab:repro-compute}.

\begin{table}[t]
\centering
\caption{Computational environment for the reported run.}
\label{tab:repro-compute}
\small
\begin{tabular}{@{}p{0.34\columnwidth}p{0.60\columnwidth}@{}}
\toprule
Component & Reported-run value \\
\midrule
Operating system & Microsoft Windows 11 Pro \\
Machine/model & HP Pro 400 G9 \\
CPU & Intel Core i5-13500 \\
CPU cores/threads & 14 cores / 20 threads \\
System memory & 16 GB \\
GPU & None used \\
Python & 3.11.9 \\
Libraries & NumPy 2.3.5, Numba 0.63.1, SciPy 1.16.3, Matplotlib 3.10.7 \\
Worker processes & 19 \\
Wall-clock time & 2.3 hours (tuning 1.6 hours) \\
\bottomrule
\end{tabular}
\end{table}

\section{Extension to H\"older Rewards on \texorpdfstring{$[0,1]^p$}{[0,1]\textasciicircum p}}
\label{app:multidim}

The upper-bound analysis of Section~\ref{app:upper-proofs} uses the structure
of the action space only in two places: an optimal action must exist, and the
stationary regret scale $h^{2/3}$ of one-dimensional Lipschitz bandits enters
through the unsafe threshold~\eqref{eq:supp-unsafe} and the phase-wise
guarantee~\eqref{eq:supp-nguyen-phase}. The optimizer-contact and curvature
arguments (Lemmas~\ref{lem:supp-contact-below-two},
\ref{lem:supp-quadratic-contact}, and~\ref{lem:supp-curvature}) concern a
single gap witness as a function of time. This section makes the resulting
extension precise for H\"older rewards on $[0,1]^p$. We follow the notation
of \citet[Appendix~G]{Nguyen2025}: $p$ is the dimension of the action space,
and $d$ remains the depth of a partition.

\subsection{Setting}

Let $p\ge1$ be an integer, let $\cA=[0,1]^p$, and let $\|\cdot\|$ be the
Euclidean norm on $\R^p$. As in \citet[Appendix~G.1]{Nguyen2025}, distances
are divided by $\sqrt p$, so that $[0,1]^p$ has diameter one. Fix
$\alpha\in(0,1]$ and $\kappa>0$. Every mean reward function is assumed to be
$(\alpha,\kappa)$-H\"older, that is, H\"older in the action with exponent
$\alpha$ and coefficient $\kappa$:
\begin{equation}
 |\mu_t(x)-\mu_t(x')|
 \le\kappa\left(\frac{\|x-x'\|}{\sqrt p}\right)^{\alpha}
 \label{eq:supp-spatial-holder}
\end{equation}
for all $x,x'\in[0,1]^p$ and $t\in[T]$. For $p=1$, this is Assumption~2 of
\citet{Nguyen2025}, who call it $(\kappa,\beta)$-H\"older. We denote its
exponent by $\alpha$ because $\beta$ is the temporal exponent here, and we
list the exponent first, as in $(\beta,\lambda)$-H\"older. For $\alpha=\kappa=1$, it is their Lipschitz
condition in dimension $p$. For $p=\alpha=\kappa=1$, it is the spatial
Lipschitz condition~\eqref{eq:spatial}. Each $\mu_t$ is continuous on the
compact set $[0,1]^p$, so an optimal action $x_t^\star$ exists at every round.

Define
\begin{equation}
 \gamma:=\frac{p+\alpha}{p+2\alpha}\in\Bigl[\frac23,1\Bigr),
 \qquad
 \kappa':=\kappa^{\frac{p}{p+2\alpha}}.
 \label{eq:supp-stationary-scale}
\end{equation}
Over a stationary horizon $h$, partitioning $[0,1]^p$ into cubes of side
$\varepsilon=(\kappa^2h)^{-1/(p+2\alpha)}$ balances the discretization error
$h\kappa\varepsilon^\alpha$ against the estimation error
$\sqrt{h\varepsilon^{-p}}$. Both are of order $\kappa'h^{\gamma}$, and
$h^\gamma$ is the minimax rate in $h$ for stationary $\alpha$-H\"older
bandits on $[0,1]^p$ \citep{kleinberg2008multi,bubeck2011xarmed}. For
$p=\alpha=\kappa=1$, $\kappa'h^\gamma=h^{2/3}$.

\begin{definition}[{H\"older gap environments on $[0,1]^p$}]
\label{def:supp-class-p}
Fix $\beta>0$ and $\lambda\ge0$. An environment belongs to
$\cH_T^p(\beta,\lambda;\alpha,\kappa)$ if its mean rewards
$\mu_t:[0,1]^p\to[0,1]$ satisfy~\eqref{eq:supp-spatial-holder} and, for every
action $x\in[0,1]^p$, the gaps $\gap_t(x)$ admit a witness $f_x$ satisfying
\eqref{eq:witness-grid}--\eqref{eq:holder} of Definition~\ref{def:holder}.
\end{definition}

Thus $\cH_T^1(\beta,\lambda;1,1)=\cH_T(\beta,\lambda)$. The temporal
condition is unchanged; only the action space and the spatial condition
differ.

\begin{definition}[{Significant shifts on $[0,1]^p$}]
\label{def:supp-unsafe-p}
An action $x\in[0,1]^p$ is \emph{unsafe} on an interval $[s_1,s_2]$ with
$s_1<s_2$ if
\begin{equation}
 \sum_{t=s_1}^{s_2}\gap_t(x)
 \ge(\log T)\,\kappa'(s_2-s_1)^{\gamma}.
 \label{eq:supp-unsafe-p}
\end{equation}
Significant shifts, the significant phases $I_1,\ldots,I_{\widetilde L}$,
and their lengths $h_1,\ldots,h_{\widetilde L}$ are defined from this test
exactly as in Definition~\ref{def:phases}.
\end{definition}

For $\alpha=\kappa=1$, the threshold in~\eqref{eq:supp-unsafe-p} is that of
\citet[Eq.~(24)]{Nguyen2025}; for $p=1$, it is their threshold for H\"older
bandits; for $p=\alpha=\kappa=1$, it is~\eqref{eq:supp-unsafe}.

\subsection{The MDBE variant and its phase-wise guarantee}

\citet[Appendix~G]{Nguyen2025} adapt MDBE in two ways. For Lipschitz rewards
on $[0,1]^p$ (their Appendix~G.1), the dyadic tree is replaced by the
$p$-adic tree, whose depth-$d$ partition $\cT_d$ consists of the $2^{pd}$
cubes of side $2^{-d}$. Blocks and depth-$d$ replays last $2^{\bar d(p+2)}$ and
$2^{d(p+2)}$ rounds, and, because an active depth-$d$ bin is sampled with
probability at least $2^{-pd}$, the confidence term of the eviction
test~\eqref{eq:supp-eviction} becomes a constant multiple of
$\log(T)\sqrt{((s_2-s_1)2^{pd})\vee4^{pd}}$. For $(\alpha,\kappa)$-H\"older
rewards on $[0,1]$ (their Appendix~G.2), blocks and depth-$d$ replays last
$2^{\bar d(1+2\alpha)}/\kappa^2$ and $2^{d(1+2\alpha)}/\kappa^2$ rounds, and the
discretization term of~\eqref{eq:supp-eviction} becomes
$4(s_2-s_1)\kappa2^{-d\alpha}$. In both cases, a depth-$d$ replay is
scheduled with the probability in~\eqref{eq:supp-replay-probability}, with
$8^d$ replaced by the depth-$d$ replay length.

Combining the two modifications gives the variant used in this section. It
uses the $p$-adic tree, blocks of $2^{\bar d(p+2\alpha)}/\kappa^2$ rounds,
depth-$d$ replays of $2^{d(p+2\alpha)}/\kappa^2$ rounds, and the eviction
threshold
\[
 c_0'\log(T)\sqrt{((s_2-s_1)2^{pd})\vee4^{pd}}
 +4(s_2-s_1)\kappa2^{-d\alpha}
\]
for a numerical constant $c_0'$. On a block of length
$h=2^{\bar d(p+2\alpha)}/\kappa^2$, the master cubes have side
$2^{-\bar d}=(\kappa^2h)^{-1/(p+2\alpha)}$, the stationary discretization
described after~\eqref{eq:supp-stationary-scale}. The variant uses $T$, $p$,
$\kappa$, and $\alpha$, but neither $\beta$ nor $\lambda$.

\begin{assumption}[{Phase-wise guarantee on $[0,1]^p$}]
\label{ass:supp-phase-p}
There is a constant $C_{p,\alpha}>0$, depending only on $p$ and $\alpha$,
such that, for every environment whose mean rewards
satisfy~\eqref{eq:supp-spatial-holder}, the variant satisfies
\begin{equation}
 \E[\Reg_T]
 \le C_{p,\alpha}(\log T)^2\,\kappa'
 \sum_{i=1}^{\widetilde L}h_i^{\gamma},
 \label{eq:supp-phase-p}
\end{equation}
where $h_1,\ldots,h_{\widetilde L}$ are the phase lengths of
Definition~\ref{def:supp-unsafe-p}.
\end{assumption}

For $p=\alpha=\kappa=1$, the variant is MDBE, and~\eqref{eq:supp-phase-p} is
Theorem~\ref{thm:supp-nguyen-phase}, proved by \citet[Theorem~2]{Nguyen2025}.
For each of the two modifications separately, \citet[Appendix~G]{Nguyen2025}
sketch how the proof of their Theorem~2 carries over, with the stationary
scale $h^{2/3}$ replaced by $h^{(p+1)/(p+2)}$ for Lipschitz rewards on
$[0,1]^p$ and by $\kappa^{1/(1+2\alpha)}h^{(1+\alpha)/(1+2\alpha)}$ for
H\"older rewards on $[0,1]$. For the combined variant, the scale is
$\kappa'h^\gamma$ and the same sketch applies. A complete proof
of~\eqref{eq:supp-phase-p} for the variant is beyond the scope of this paper,
so we state the results of this section under
Assumption~\ref{ass:supp-phase-p}; nothing else about the policy is used.

\subsection{Minimum phase duration and regret for \texorpdfstring{$0<\beta\le2$}{0 < β ≤ 2}}

\begin{lemma}[{Minimum phase duration on $[0,1]^p$}]
\label{lem:supp-phase-p}
Fix $0<\beta\le2$ and $\lambda>0$, and suppose that $\kappa'\log T>3$. For
every environment in $\cH_T^p(\beta,\lambda;\alpha,\kappa)$, every completed
significant phase of Definition~\ref{def:supp-unsafe-p} has length
\begin{equation}
 h\ge
 \left(\frac{\kappa'T^\beta\log T}{2\theta_\beta\lambda}\right)^{\frac1\eta},
 \qquad
 \eta:=\beta+1-\gamma,
 \label{eq:supp-phase-p-length}
\end{equation}
where $\theta_\beta$ is the constant of
Lemma~\ref{lem:supp-contact-below-two}. If $\lambda=0$,
no significant phase is completed.
\end{lemma}

\begin{proof}
Let $I_i=[\tau_{i-1},\tau_i)$ be a completed phase and let
$h=\tau_i-\tau_{i-1}$. If $h\le2$, every interval
$[s_1,s_2]\subseteq[\tau_{i-1},\tau_i]$ has span $s_2-s_1\in\{1,2\}$ and contains at most
three rounds. Since gaps lie in $[0,1]$, the cumulative gap of any action on
such an interval is at most $3<\kappa'\log T\le(\log T)\kappa'(s_2-s_1)^\gamma$.
No action can then be unsafe on a subinterval of $[\tau_{i-1},\tau_i]$,
which contradicts
completion. Hence $h\ge3$.

Set $t_0:=\tau_{i-1}+1$ and choose $x_0\in\argmax_x\mu_{t_0}(x)$. Since
$\tau_{i-1}\ge1$ and $\tau_{i-1}+2\le\tau_i\le T$, the sampled time
$u_0=t_0/T$ is interior. The witness
$f_{x_0}$ vanishes at $u_0$ and is nonnegative at every sampled time, and
Lemma~\ref{lem:supp-contact-below-two} involves only this function of time.
It therefore applies verbatim and gives, for every
$t\in[\tau_{i-1},\tau_i]$,
\[
 \gap_t(x_0)\le \theta_\beta\lambda\left(\frac{h}{T}\right)^{\beta},
\]
because $|t-t_0|\le h$. Since the phase is completed, $x_0$ is unsafe on some
interval $[s_1,s_2]\subseteq[\tau_{i-1},\tau_i]$. With
$\ell:=s_2-s_1\in\{1,\ldots,h\}$ and
$\ell+1\le2\ell$,
\[
 (\log T)\kappa'\ell^{\gamma}
 \le\sum_{t=s_1}^{s_2}\gap_t(x_0)
 \le2\theta_\beta\lambda\left(\frac{h}{T}\right)^{\beta}\ell.
\]
Since $\gamma<1$ and $\ell\le h$, it follows that
\[
 2\theta_\beta\lambda\frac{h^\beta}{T^\beta}
 \ge(\log T)\kappa'\ell^{\gamma-1}
 \ge(\log T)\kappa'h^{\gamma-1},
\]
that is, $h^{\eta}\ge\kappa'T^\beta\log T/(2\theta_\beta\lambda)$, which
is~\eqref{eq:supp-phase-p-length}.

If $\lambda=0$, Lemma~\ref{lem:supp-contact-below-two} shows that
$\gap_t(x_0)=0$ at every sampled time. Then $x_0$ is never unsafe, and no
phase is completed.
\end{proof}

\begin{theorem}[{Upper bound on $[0,1]^p$ up to order two}]
\label{thm:supp-upper-p}
Suppose that Assumption~\ref{ass:supp-phase-p} holds, fix $0<\beta\le2$, and
suppose that $\kappa'\log T>3$. There is a constant $C>0$, depending only on
$\beta$, $p$, and $\alpha$, such that, for every environment in
$\cH_T^p(\beta,\lambda;\alpha,\kappa)$, the variant satisfies
\begin{equation}
 \E[\Reg_T]
 \le C\min\Bigl\{T,\;(\log T)^2\kappa'T^{\gamma}
 +(\log T)^{2-\frac{1-\gamma}{\eta}}\,
 \kappa'^{\frac\beta\eta}\,
 T^{\frac{1-\gamma+\beta\gamma}{\eta}}\,
 \lambda^{\frac{1-\gamma}{\eta}}\Bigr\},
 \label{eq:supp-upper-p}
\end{equation}
where $\eta=\beta+1-\gamma$. The variant uses neither $\beta$ nor $\lambda$.
\end{theorem}

\begin{proof}
If $\lambda=0$, Lemma~\ref{lem:supp-phase-p} shows that there is a single
phase, and~\eqref{eq:supp-phase-p} gives
$\E[\Reg_T]\le C_{p,\alpha}(\log T)^2\kappa'T^\gamma$. Let $\lambda>0$, and
let $h_{\min}$ denote the right-hand side
of~\eqref{eq:supp-phase-p-length}. Every phase except the terminal one is
completed, so Lemma~\ref{lem:supp-phase-p} gives
$\widetilde L\le1+T/h_{\min}$. Because $z\mapsto z^\gamma$ is concave and
$\sum_ih_i=T$,
\begin{align*}
 \sum_{i=1}^{\widetilde L}h_i^{\gamma}
 &\le\widetilde L^{1-\gamma}T^{\gamma}
 \le T^{\gamma}+T^{\gamma}\Bigl(\frac{T}{h_{\min}}\Bigr)^{1-\gamma}\\
 &=T^{\gamma}+T h_{\min}^{-(1-\gamma)},
\end{align*}
where the second inequality uses $(1+z)^{1-\gamma}\le1+z^{1-\gamma}$ for
$z\ge0$. By~\eqref{eq:supp-phase-p-length},
\begin{align*}
 &\kappa'T h_{\min}^{-(1-\gamma)}
 =(2\theta_\beta)^{\frac{1-\gamma}{\eta}}\kappa'T
 \left(\frac{\lambda}{\kappa'T^\beta\log T}\right)^{\frac{1-\gamma}{\eta}}\\
 &\quad=(2\theta_\beta)^{\frac{1-\gamma}{\eta}}\,
 \kappa'^{\frac\beta\eta}\,
 T^{\frac{1-\gamma+\beta\gamma}{\eta}}\,
 \lambda^{\frac{1-\gamma}{\eta}}\,
 (\log T)^{-\frac{1-\gamma}{\eta}},
\end{align*}
because $1-(1-\gamma)/\eta=\beta/\eta$ and
$1-\beta(1-\gamma)/\eta=(1-\gamma+\beta\gamma)/\eta$. Moreover,
$(2\theta_\beta)^{(1-\gamma)/\eta}\le2\theta_\beta$ because
$(1-\gamma)/\eta<1$ and $2\theta_\beta\ge1$.
Substituting these bounds into~\eqref{eq:supp-phase-p}
gives~\eqref{eq:supp-upper-p}. Finally, $\Reg_T\le T$ deterministically
because every gap lies in $[0,1]$.
\end{proof}

\begin{corollary}[Regret rate]
\label{cor:supp-upper-p}
Under the assumptions of Theorem~\ref{thm:supp-upper-p}, substituting
\eqref{eq:supp-stationary-scale} into~\eqref{eq:supp-upper-p} gives
\begin{equation*}
 \E[\Reg_T]
 =\widetilde O\Bigl(
 \kappa^{\frac{p}{p+2\alpha}}T^{\frac{p+\alpha}{p+2\alpha}}
 +\kappa^{\frac{p\beta}{\alpha+\beta(p+2\alpha)}}\,
 T^{\frac{\alpha+\beta(p+\alpha)}{\alpha+\beta(p+2\alpha)}}\,
 \lambda^{\frac{\alpha}{\alpha+\beta(p+2\alpha)}}\Bigr),
\end{equation*}
where $\widetilde O$ hides logarithmic factors and constants depending only
on $\beta$, $p$, and $\alpha$. For $p=\alpha=\kappa=1$, the two terms are
$T^{2/3}$ and $T^{(2\beta+1)/(3\beta+1)}\lambda^{1/(3\beta+1)}$,
and~\eqref{eq:supp-upper-p}, including its logarithmic factors, is
Theorem~\ref{thm:supp-upper-below-two}.
\end{corollary}

\subsection{Higher orders}

\begin{proposition}[{Upper bound on $[0,1]^p$ for $\beta>2$}]
\label{prop:supp-upper-p-higher}
Suppose that Assumption~\ref{ass:supp-phase-p} holds, fix $\beta>2$, and
suppose that $T\ge2\lceil\beta\rceil-1$ and $\kappa'\log T>3$. There is a
constant $C>0$, depending only on $\beta$, $p$, and $\alpha$, such that, for
every environment in $\cH_T^p(\beta,\lambda;\alpha,\kappa)$, the variant
satisfies
\begin{equation}
 \E[\Reg_T]
 \le C\min\Bigl\{T,\;(\log T)^2\kappa'T^{\gamma}
 +(\log T)^{2-\frac{1-\gamma}{3-\gamma}}\,
 \kappa'^{\frac{2}{3-\gamma}}\,
 T^{\frac{1+\gamma}{3-\gamma}}\,
 (1+\lambda)^{\frac{1-\gamma}{3-\gamma}}\Bigr\}.
 \label{eq:supp-upper-p-higher}
\end{equation}
By~\eqref{eq:supp-stationary-scale}, the second term is, up to logarithmic
factors,
\[
 \kappa^{\frac{2p}{2p+5\alpha}}\,T^{\frac{2p+3\alpha}{2p+5\alpha}}\,
 (1+\lambda)^{\frac{\alpha}{2p+5\alpha}}.
\]
For $p=\alpha=\kappa=1$, the exponents of $T$, $1+\lambda$, and $\log T$ in
the second term are $5/7$, $1/7$, and $13/7$, as in
Theorem~\ref{thm:supp-upper-higher}.
\end{proposition}

\begin{proof}
Lemma~\ref{lem:supp-curvature} uses only that sampled gaps lie in $[0,1]$, so
it applies verbatim and yields a witness family with
$M_2:=\sup_x\|f_x''\|_\infty\le C_\beta(1+\lambda)$. Let
$I_i=[\tau_{i-1},\tau_i)$ be a completed phase of length $h$. As in the proof of
Lemma~\ref{lem:supp-phase-p}, $h\ge3$, and by
Lemma~\ref{lem:supp-quadratic-contact} the action $x_0$ optimal at
$t_0=\tau_{i-1}+1$ satisfies $\gap_t(x_0)\le M_2(h/T)^2$ for every
$t\in[\tau_{i-1},\tau_i]$. If
$M_2=0$, then $x_0$ cannot be unsafe, so no phase is completed and the bound
reduces to the stationary term. Otherwise, $x_0$ is unsafe on an interval of
span $\ell\le h$, so
\[
 (\log T)\kappa'\ell^{\gamma}\le2M_2\Bigl(\frac hT\Bigr)^2\ell,
\]
and hence, as in the proof of Lemma~\ref{lem:supp-phase-p},
$h^{3-\gamma}\ge\kappa'T^2\log T/(2M_2)$.
The computation in the proof of Theorem~\ref{thm:supp-upper-p}, with $\beta$
replaced by $2$, $\eta$ by $3-\gamma$, and $\theta_\beta\lambda$ by $M_2$, gives
the right-hand side of~\eqref{eq:supp-upper-p-higher} with $M_2$ in place of
$1+\lambda$, up to a factor $2^{(1-\gamma)/(3-\gamma)}\le2$. The bound
$M_2\le C_\beta(1+\lambda)$ and the cap $\Reg_T\le T$ complete the proof.
\end{proof}

\begin{remark}[Scope of the extension]
\label{rem:supp-p-scope}
The variant needs $p$, $\kappa$, and $\alpha$, as in
\citet[Appendix~G]{Nguyen2025}, so adaptivity is claimed only with respect
to the temporal parameters $\beta$ and $\lambda$. For $p=\alpha=\kappa=1$,
Corollary~\ref{thm:supp-minimax-lower} shows that
Theorem~\ref{thm:supp-upper-p} is minimax optimal up to logarithmic factors.
\end{remark}

\end{document}